\documentclass[10pt,twocolumn,letterpaper]{article}

\usepackage[pagenumbers]{cvpr} 

\usepackage{microtype}
\usepackage{multirow}
\usepackage{colortbl}
\usepackage{array}
\usepackage{bm}
\usepackage{makecell}

\newcommand{\method}{EfficientStream\xspace}
\newcommand{\tok}[1]{\texttt{\small </#1>}}
\newcommand{\ours}{\rowcolor{gray!12}}

\usepackage{soul}

\newcommand{\KL}{\mathrm{KL}}

\definecolor{cvprblue}{rgb}{0.21,0.49,0.74}
\definecolor{rowblue}{RGB}{220, 230, 242}
\usepackage[pagebackref,breaklinks,colorlinks,allcolors=cvprblue]{hyperref}

\def\confName{CVPR}
\def\confYear{2027}

\title{\method:\\Towards Real-Time Streaming Video Understanding on Mobile Devices}

\author{
Ahmed Heakl$^{1*}$ \quad Abdelrahman Elsayed$^{1*}$ \quad Rana Zayed$^{1}$\\
Abdelrahman M Shaker$^{1}$ \quad Fahad Shahbaz Khan$^{1,2}$ \quad Salman Khan$^{1,2}$\\[0.4em]
$^{1}$Mohamed bin Zayed University of Artificial Intelligence, UAE \quad $^{2}$Apertix, UAE\\[0.3em]
{\small\url{https://ahmedheakl.github.io/EfficientStream/}}
}

\begin{document}

\newif\iftokunified
\tokunifiedfalse
\definecolor{tokAll}{HTML}{222222}
\definecolor{tokSilence}{HTML}{6B6B6B}
\definecolor{tokStandby}{HTML}{2B7A8C}
\definecolor{tokObserve}{HTML}{1E8A4C}
\definecolor{tokSummary}{HTML}{5A36B8}
\definecolor{tokResponse}{HTML}{D2601A}
\makeatletter
\renewcommand{\tok}[1]{{\iftokunified\color{tokAll}\else\@ifundefinedcolor{tok#1}{\color{tokAll}}{\color{tok#1}}\fi\texttt{\small </#1>}}}
\makeatother

\twocolumn[{%
\renewcommand\twocolumn[1][]{#1}%
\maketitle
\vspace{-2.2em}
\begin{center}
    \centering
    \includegraphics[width=0.95\linewidth]{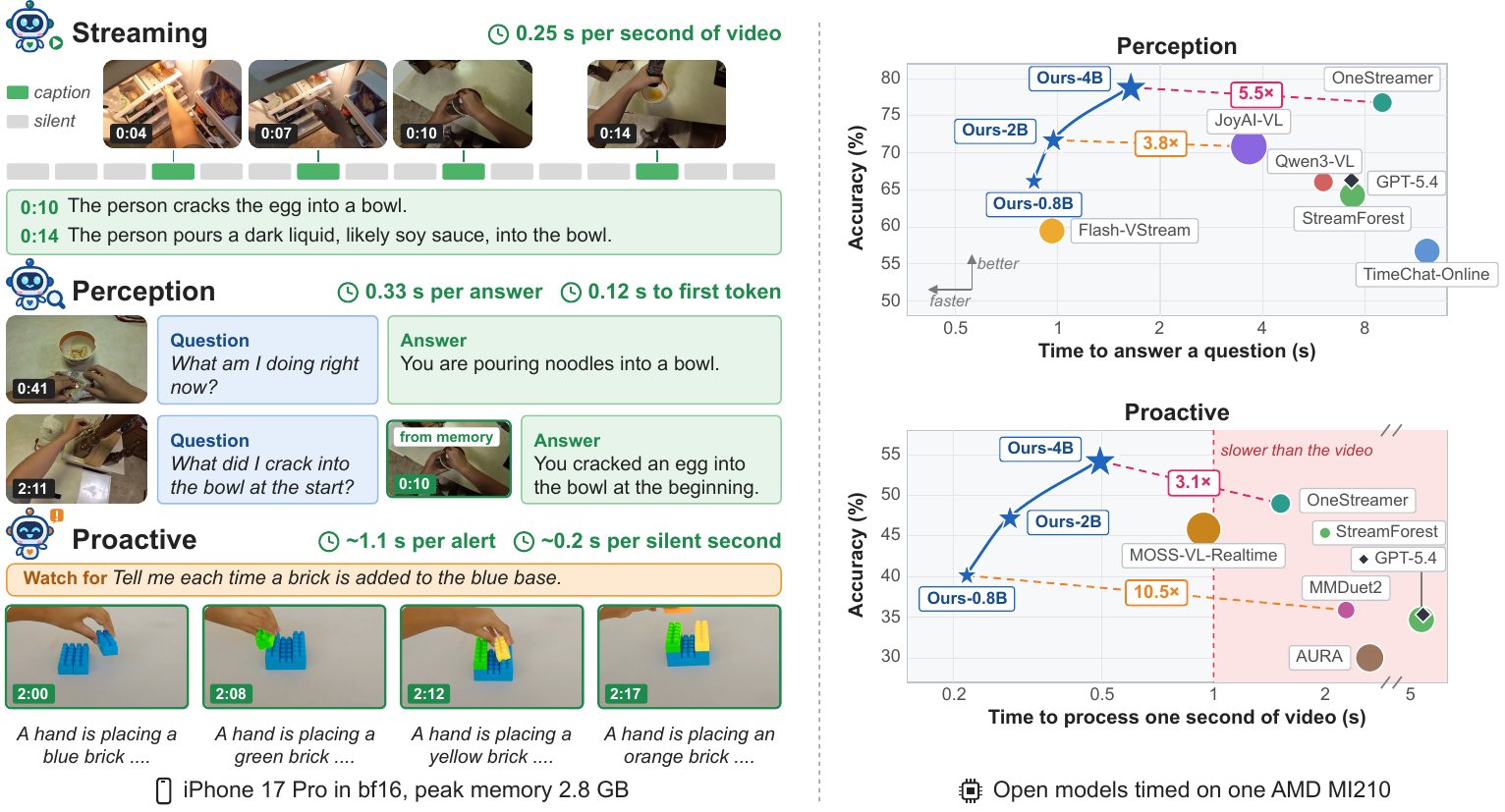}  
    \vspace{-0.5em}
    \captionof{figure}
{\textbf{\method streams, perceives and responds proactively in real time on a phone.}
    Left, \method-0.8B live on an iPhone~17~Pro.
    Right, accuracy against time on an MI210 for open models (\cref{tab:sota}), as very few video LLMs can run on a phone. Perception averages OVO-Bench, StreamingBench and ODV-Bench, proactive response the proactive benchmarks, and circles grow with model size.}
    \label{fig:teaser}
\end{center}
}]

\maketitle
\begingroup\renewcommand\thefootnote{*}\footnotetext{Equal contribution.}\endgroup
\makeatletter\def\endabstract{\par\vspace{12pt}}\makeatother
\begin{abstract}
A video assistant on a phone or smart glasses must keep pace with the camera, retrieve events from long ago, and speak only when it should. Current streaming video LLMs miss at least one. Rebuilding the context at every step is slower than real time, keeping only recent frames forgets the past, and most models answer before the awaited event and keep answering after it. The fix for all three is to avoid redundant work at every chunk. We present \method, a streaming video LLM that does not rebuild its context at every step, stores each chunk once, and is trained to answer once per event. It caches the context and, in hybrid models, evicts old chunks only from the attention layers. Evicted keys and values go to disk, and a question about the past places them back without re-encoding any frame. We trace early and redundant answers to training streams that end at the answer and do not show the model its mistakes. Timing correction extends these streams past the answer and trains on the model's rollouts, relabeling only its wrong answers, raising OVO-Timing F1 by 7.8\%. \method sets a new accuracy--latency frontier among streaming video LLMs. On a GPU, caching makes \method-0.8B 2.6$\times$ faster than rebuilding its context, at comparable accuracy. On an iPhone~17~Pro, \method-0.8B streams live video for an hour on 8\% of the battery, with a 0.12\,s time to first token.
\end{abstract}

\section{Introduction}
\label{sec:intro}

\begin{figure*}[t]
\centering
\includegraphics[width=\linewidth]{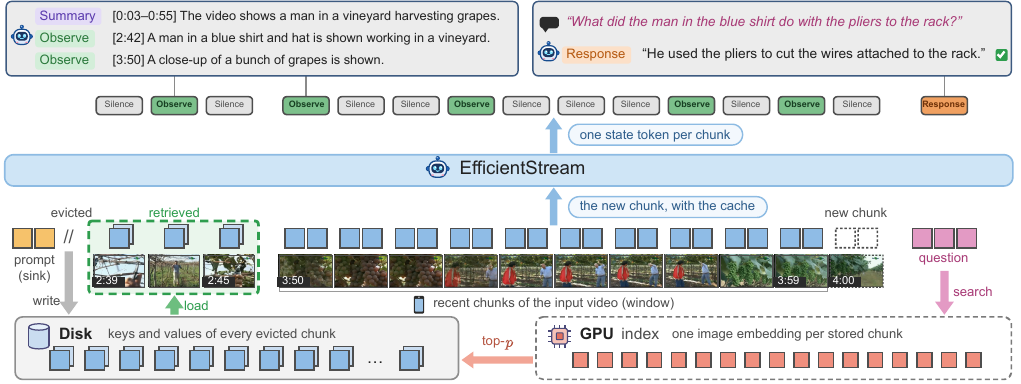}  
\vspace{-1.2em}
\caption{\textbf{\method overview.} \method reads a live video, for example from a phone camera, and after reading each chunk emits one state token: \tok{Silence}, \tok{Standby}, \tok{Observe} (a caption), \tok{Summary} (an event summary), or \tok{Response} (an answer). The GPU cache holds the system prompt, as an attention sink, and a window of recent chunks. Evicted chunks ($/\!/$) move to disk, and one image embedding per chunk stays on the GPU as a search index. A question about the past places the retrieved keys and values back into the cache without re-encoding any frame. Here, \method-0.8B answers a question at 4:00 with the chunks at 2:39--2:45, long after they left the window.}
\label{fig:overview}
\end{figure*}

Smart glasses and mobile phones see the world as a continuous stream. A video assistant on these devices must do three things while the video keeps playing: keep pace with the camera, retrieve events that left its view long ago, and speak only when an awaited event occurs. Running the assistant on the device keeps private video local and removes network latency, but it leaves only a mobile processor and a memory budget to meet all three. Current streaming video LLMs miss at least one of them, and each fix creates the next problem.

The first obstacle is speed. Several streaming models~\cite{zeng2026onestreamer,li2026videochat3} rebuild their context at every step, so most of each step repeats computation done in the step before. This makes OneStreamer~\cite{zeng2026onestreamer} 1.5$\times$ slower than real time even on a cloud GPU. Caching the context~\cite{chen2024videollmonline,wang2025mmduet2} removes the repetition, but the cache grows with the stream until it exceeds the device memory. The cache must therefore be bounded, which means evicting old chunks.

Evicting old chunks, however, makes the model forget them. A model that keeps only a window of recent chunks~\cite{shen2026simplestream,xu2025streamingvlm} cannot answer a question about an earlier one. Retrieving the past frames restores this ability, but they must be encoded again, which more than doubles the time to first token (TTFT). Retrieving stored keys and values instead~\cite{di2025rekv} avoids the encoding, but every stored key is scored against the question, so the cost grows with the stream.

Even a model that is fast and remembers the past is unusable on a wearable if it speaks at the wrong time. Most proactive models~\cite{zeng2026onestreamer,wang2025mmduet2,zheng2026emgarde,xia2025streamo,yang2026magevl,wang2025omnimmi} answer before the awaited event, and many keep answering after it, which reaches the user as false alerts and repeated interruptions. We trace both errors to the training data. Almost every proactive training stream ends at its answer, so the model does not learn what to do afterwards, and no stream contains the model's mistakes, so it does not learn to recover from them.

\noindent We present \textit{\method}, a streaming video LLM that addresses all three by avoiding redundant work. It does not rebuild its context at every step, stores each chunk once, and is trained to answer once per event (\cref{fig:overview}). \textbf{It runs in real time on an iPhone~17~Pro and sets a new accuracy--latency frontier among streaming video LLMs} (\cref{fig:teaser}).

\begin{itemize}
    \item \textbf{Streaming cache:} We cache the context and bound it with a window of recent chunks. Since most layers of our hybrid models keep a fixed-size state~\cite{yang2025gateddeltanet}, only the attention layers evict. Streaming is 2.6$\times$ faster than rebuilding the context, at most 0.5\% lower on every benchmark.
    \item \textbf{KV memory:} We move the evicted keys and values to disk and find them with one image embedding per chunk, so a question about the past places them back without encoding any frame again. On such questions, TTFT is 3.3$\times$ lower than with re-encoded frames and 8$\times$ lower than with key scoring, and accuracy rises by up to 4.9\%.
    \item \textbf{Timing correction:} We extend the training streams past the answer and train on the model's rollouts, relabeling only its wrong answers. This raises OVO-Timing F1 by 7.8\%, more than GRPO~\cite{shao2024deepseekmath} at half the GPU-hours.
    \item \textbf{On-device result:} Together, these let \method-0.8B stream live video on an iPhone~17~Pro at 0.25\,s per second of video, with a TTFT of 0.12\,s, for an \textit{hour} while utilizing just 8\% of the battery.
\end{itemize}

\begin{table}[t]
\centering
\def\cm{\textcolor[HTML]{1E9E3E}{\usefont{U}{pzd}{m}{n}\char51}}
\def\xm{\textcolor[HTML]{E0262B}{\usefont{U}{pzd}{m}{n}\char55}}
\def\hb#1{\multicolumn{1}{c|}{\textbf{#1}}}
\def\ob#1{\multicolumn{1}{c|}{#1}}
\resizebox{\linewidth}{!}{%
\setlength{\tabcolsep}{3.4pt}
\begin{tabular}{l cccccccc}
\toprule
\multicolumn{1}{l|}{\textbf{Method}} & \hb{Cache} & \hb{Evict} & \hb{Retrieve} & \hb{Index} & \hb{Hybrid} & \hb{Proactive} & \hb{Relabel} & \textbf{Phone} \\
\midrule
VideoLLM-online~\cite{chen2024videollmonline} & \cm & \xm & \xm & \xm & \xm & \cm & \xm & \xm \\
\rowcolor[HTML]{EBEBEB} OneStreamer~\cite{zeng2026onestreamer} & \xm & \cm & \xm & \xm & \xm & \cm & \xm & \xm \\
MMDuet2~\cite{wang2025mmduet2} & \cm & \xm & \xm & \xm & \xm & \cm & \xm & \xm \\
\rowcolor[HTML]{EBEBEB} StreamingVLM~\cite{xu2025streamingvlm} & \cm & \cm & \xm & \xm & \xm & \xm & \xm & \xm \\
DeltaS~\cite{kwon2026deltas} & \cm & \cm & \xm & \xm & \cm & \xm & \xm & \xm \\
\rowcolor[HTML]{EBEBEB} ReKV~\cite{di2025rekv} & \cm & \cm & \cm & \xm & \xm & \xm & \xm & \xm \\
\midrule
\rowcolor[HTML]{E6EEF8} \multicolumn{1}{l|}{\textbf{\method (Ours)}} & \ob{\cm} & \ob{\cm} & \ob{\cm} & \ob{\cm} & \ob{\cm} & \ob{\cm} & \ob{\cm} & \cm \\
\bottomrule
\end{tabular}}
\vspace{-0.6em}
\caption{\textbf{Comparison with related methods.} \emph{Cache} reuses past KV. \emph{Evict} drops old chunks from attention. \emph{Retrieve} brings evicted chunks back. \emph{Index} finds them by image embedding on GPU. \emph{Hybrid} supports Gated DeltaNet layers. \emph{Relabel} fixes mistimed answers in its rollouts. \emph{Phone}: the released model runs in real time on a phone. Only \method handles all eight.}
\label{tab:compare}
\vspace{-1.5em}
\end{table}

\section{Related Work}
\label{sec:related}

\noindent\textbf{Streaming video LLMs.}
VideoLLM-online~\cite{chen2024videollmonline} introduced video streaming dialogue.
It feeds frames to a language model one at a time, trains it with a streaming EOS loss to stay silent on frames that need no answer, and keeps a KV cache over the stream.
Later work separates perception from response generation~\cite{qian2025dispider,ding2025streammind}, builds streaming instruction data~\cite{xia2025streamo,chen2025livecc,wang2025streambridge}, or adds memory modules~\cite{zhang2025flashvstream,zeng2025streamforest,huang2025online,song2024moviechat}.
OneStreamer~\cite{zeng2026onestreamer} trains a 4B model that uses five state tokens to write a caption memory and respond proactively.
Several foundation models now also have streaming variants~\cite{yang2026magevl,wang2026mossvl,li2026videochat3,yao2026joyaivl}, although a simple baseline that gives an offline model the 4 most recent frames matches many of them~\cite{shen2026simplestream}.
Benchmarks cover perception and memory~\cite{streamingbench,li2025ovobench,huang2025online,xiong2025streamchat}, proactive response~\cite{wang2025proactivevideoqa,wang2025omnimmi,fu2025vispeak,yu2025eyeswideopen,du2026liveprobench}, and other kinds of streams~\cite{lin2025ostbench,wang2025streameqa,li2026ovosbench,hu2026fastbench,shi2026river,zhang2026streamarena}.\\
\noindent\textbf{KV caches and memory for streaming video.}
One line of work bounds the cache by compressing or evicting visual tokens~\cite{kim2025infinipotv,yang2025streammem,chen2025streamingtom,zhang2026hermes,kwon2026deltas}. StreamingVLM~\cite{xu2025streamingvlm} brings attention sinks~\cite{xiao2024streamingllm} and contiguous positions to video. AURA~\cite{lu2026aura} reuses its cache with a floating window, but recomputes the whole window each time it drops old chunks. DeltaS~\cite{kwon2026deltas} keeps the chunks that change the Gated DeltaNet state of a hybrid model the most and evicts the rest from its attention layers, without retrieving them later.
ReKV~\cite{di2025rekv} offloads the KV cache to RAM or disk and retrieves it by scoring the stored keys against the question. 
Other methods decide when to look back~\cite{zhang2026streamscout,chen2026flashback,liang2026oasis} or keep text and entity memories~\cite{fan2026folio,li2026memo}.
In contrast, our cache retrieves the chunks that hybrid models evict from their attention layers, which neither DeltaS nor ReKV does. \Cref{tab:compare} compares these methods with ours. Beyond them, \method searches a GPU index of one image embedding per chunk instead of scoring stored keys~\cite{di2025rekv}. Our cache does not need a rebuild when the window fills up, and the caption memory triggers summaries when the scene changes and drops repeated captions.

\noindent\textbf{Learning when to respond.}
Most streaming models learn when to respond from per-frame labels~\cite{chen2024videollmonline,xia2025streamo,zeng2026onestreamer}, and others add reinforcement learning~\cite{yao2026joyaivl,wang2025mmduet2}. Our correction instead runs in rounds. Each round keeps the mistakes of the model in its history and relabels only the mistimed decisions, so each one gets a direct target instead of a sequence-level reward. A KL term anchors every other decision to the model of the previous round, hence preventing policy drift.

\section{Method}
\label{sec:method}

\subsection{Preliminaries}
\label{sec:prelim}

\noindent\textbf{Video streaming dialogue.}
Our model receives a video as a stream and, at every step, decides whether to speak and what to say (\cref{fig:overview}). We split the stream into chunks of fixed duration, and the model takes one action per chunk. At step $t$, the model $\pi_\theta$ receives a user turn $u_t$ with the $f$ frames of that chunk and a time tag, and replies with a state token $a_t$~\cite{zeng2026onestreamer}, optionally followed by text $y_t$. The stream context is then $s_{\le t} = \big[\,p;\; u_1, a_1, y_1;\; \dots;\; u_t, a_t, y_t\,\big]$ where $p$ is the system prompt. 
The model works in three modes, which use different state tokens $a_t$. In caption mode, it stays silent (\tok{Silence}) or writes a caption (\tok{Observe}) or an event summary (\tok{Summary}) into its memory. In answer mode, it answers a question (\tok{Response}) from memory and recent frames. In proactive mode, the user asks it to respond when an event occurs, and at every step it decides whether to respond (\tok{Response}) or wait, with \tok{Standby} while evidence for the pending question builds up and \tok{Silence} otherwise.

\noindent\textbf{Supervised training.}
We train our model on records of video frames, states, a question, and its answer. At every step, the label $a^\ast_t$ is the state token the model should emit. Since silence tokens usually dominate streaming records~\cite{zeng2026onestreamer}, we subsample them to keep our training data balanced. We use standard SFT loss, and call the resulting model $\pi_0$.

\subsection{Streaming cache}
\label{sec:cache}

\noindent\textbf{Caching the context.}
Rebuilding the context from the last $W$ chunks at every step~\cite{li2025ovobench,streamingbench} wastes work, since only one chunk is new. To keep up with the stream, we instead keep the state of every layer across steps. Our 0.8B and 2B models are built on Qwen3.5~\cite{qwen2026qwen35}, a hybrid architecture with one attention layer after every three Gated DeltaNet layers~\cite{yang2025gateddeltanet}, and our 4B model on Qwen3-VL~\cite{bai2025qwen3vl}, which uses attention in every layer. An attention layer $\ell \in \mathcal{L}_A$ keeps keys and values $K^\ell, V^\ell$ for every token, while a Gated DeltaNet layer $\ell \in \mathcal{L}_D$ keeps a fixed-size state $S^\ell$ ($\mathcal{L}_D$ is empty for the 4B model). The cache after step $t$ is $\mathcal{C}_t = (\{K^\ell_t, V^\ell_t\}_{\ell \in \mathcal{L}_A}, \{S^\ell_t\}_{\ell \in \mathcal{L}_D})$. Step $t$ encodes only its $f$ frames and prefills only $u_t$ on top of $\mathcal{C}_{t-1}$, and $a_t, y_t$ are appended as they are decoded. The keys and values of the attention layers still grow, so the cache must be bounded.\\
\noindent\textbf{Bounding the context window.}
We bound the cache with a window of the last $W$ chunks. The tokens of the system prompt $p$ do not get evicted and serve as an attention sink~\cite{xiao2024streamingllm}. When the window is full, we evict the oldest step $\tau{=}t{-}W$ by removing its keys and values from every attention layer. To save memory while maintaining fine-grained details of the current scene, the window is stored at 640$\times$360, but the newest chunk is kept at high resolution. When the next chunk $t$ arrives, we roll back the high-resolution chunk $t-1$, prefill it at low resolution, and add the newest chunk $t$. \\
\noindent\textbf{Re-indexing cache positions.}
Eviction of past chunks leaves a gap in the rotary positions~\cite{su2024roformer}. If we kept the original positions, they would grow with the stream and soon leave the range seen in training. To avoid this, we re-index the context tokens after each eviction so that positions stay contiguous. Since the rotary embedding of position $m$ is a rotation $R_m$, a cached key can be shifted by $\Delta$ positions without recomputation, $k^{(m-\Delta)} = R_{-\Delta} k^{(m)}$. 

\begin{figure}[t]
\centering
\includegraphics[width=\linewidth]{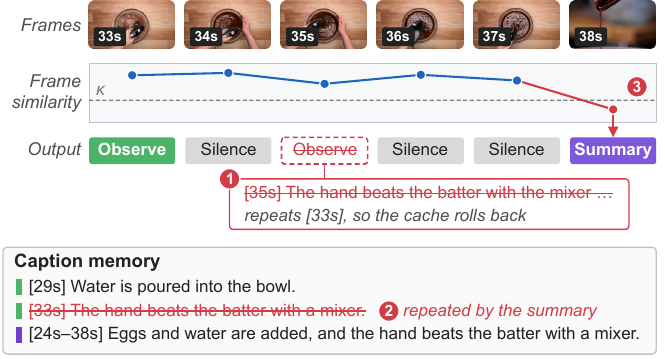}  
\vspace{-1.4em}
\caption{\textbf{Keeping the caption memory free of repeats.}
    (1)~A new caption whose first six tokens repeat the previous caption is rolled back, and the step counts as silence. (2)~A summary removes the captions whose text it repeats. (3)~When the similarity between frames falls below $\kappa$, the model is forced to write a summary.}
\label{fig:captions}
\vspace{-1.0em}
\end{figure}

\subsection{Two-level memory}
\label{sec:memory}

The window keeps every step cheap, but a question may refer to a chunk evicted long ago. We therefore keep two memories. The first is a question-agnostic caption memory. It holds the model's captions and summaries and is placed in the context in full at question time. The second is a question-specific KV memory. It holds the KV cache of the evicted chunks, and each question retrieves only the chunks it needs.\\
\noindent\textbf{Caption memory with triggered summaries.}
Summaries are most useful at event boundaries, but small models often miss these boundaries and do not write a summary there. Since a boundary is usually visible as an abrupt change between frames~\cite{gygli2017ridiculously,soucek2020transnetv2}, we detect it independently of the model (\cref{fig:captions}). We embed the first frame of every chunk with MobileCLIP2-S0~\cite{faghri2025mobileclip2}. When the cosine similarity between neighboring chunks falls below $\kappa$, we force the model's output to begin with \tok{Summary} and let it write the rest. We calibrate $\kappa{=}0.38$ on validation records so that triggered summaries are as frequent as in the training data, and suppress triggers within 8 chunks of the previous summary.\\
\noindent\textbf{Deduplicating the context.} Each event should appear in the context only once. First, we check that the first six tokens of a new caption do not repeat the previous caption. Otherwise, we replace the new caption with \tok{Silence} (\cref{fig:captions}). Second, once a summary is written, we remove captions whose text is 90\% similar in edit distance to the summary.

\begin{figure*}[t]
    \centering
    \includegraphics[width=\textwidth]{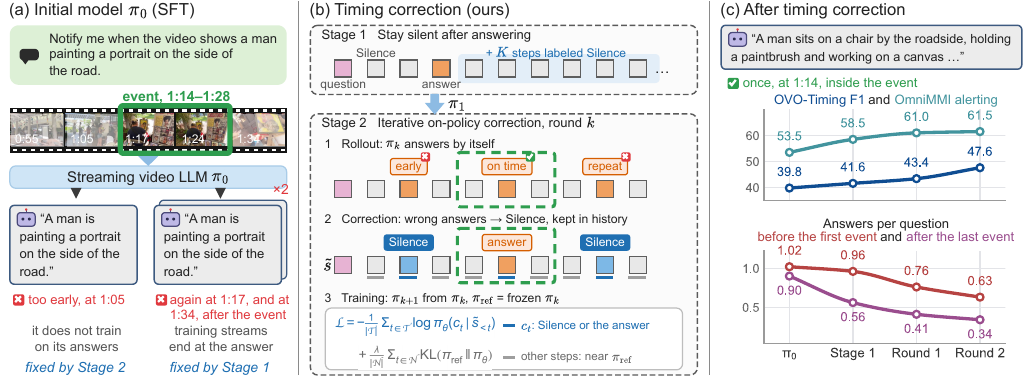}
    \vspace{-1.3em}
    \caption{\textbf{Timing correction.} (a)~The SFT model $\pi_0$ alerts too early on an OmniMMI clip and again after the event. (b)~Stage~1 adds silence after the answer, and each round of Stage~2 relabels the model's wrong answers in its history (blue: cross-entropy targets, gray: KL toward $\pi_k$). (c)~Our final model alerts once, inside the event. Stage~1 mostly cuts late answers, and Stage~2 cuts early and late ones (\cref{tab:timing}).}
    \label{fig:training}
    \vspace{-1.0em}
\end{figure*}

\noindent\textbf{KV memory on disk.}
Captions keep the gist of the past but lose visual detail, so a question about an old chunk may still need its frames. Re-encoding these frames makes answering slow (supplementary material). However, their KV cache was already computed during streaming, so we write it to disk instead of discarding it. To save storage, we quantize it to 4 bits with per-channel keys and per-token values~\cite{liu2024kivi}. \\
\noindent\textbf{Retrieval.}
To find the blocks that a question needs, we keep the MobileCLIP2-S0 embedding $e_\tau \in \mathbb{R}^{512}$ of every stored step on the GPU as a search index, so that a question is matched without reading the stored blocks from disk. Given a question $q$ with text embedding $\phi(q)$, we score every stored step $\tau$ by
\begin{equation}
    r_\tau = z\big(\cos(e_\tau, \phi(q))\big) + \beta\, z\big(\log(1 + \sigma^2_\tau)\big) + \gamma\, z(\tau),
\end{equation}
where $\tau \in \{1, \dots, t{-}W\}$ indexes the steps that have left the window, and $z(\cdot)$ standardizes a term to zero mean and unit variance over these steps. The first term matches the question to the frame of the step. The second prefers sharp frames, since the variance of the Laplacian $\sigma^2_\tau$ is low for blurred frames. The third prefers recent steps, to keep track of the latest view of each object. We use $\beta{=}0.3$ and $\gamma{=}1$. Among the 32 highest-scoring steps, at least 3 chunks apart, we keep the smallest set whose softmax mass over $r$ reaches 0.9 (top-$p$ selection), so a specific question retrieves a few blocks and a vague one retrieves more. 

\noindent\textbf{Answer prompt.}
We do not answer from the live cache, since it is filled with silence tokens interleaved with frames. Instead, we build a new cache for each question (an example is in the supplementary material). We first prefill the system prompt and the caption memory. We then place the retrieved steps without prefilling them. Their KV blocks are read from disk, dequantized and placed in temporal order. Each block still carries the RoPE positions of its step, so we rotate only its keys by $R_\Delta$ as in \cref{sec:cache}, such that the blocks follow the caption memory back to back. Finally, we prefill the frames window, from the vision features computed during streaming so that the vision encoder does not run again, and then the question. The placed blocks enter only the attention layers, since the Gated DeltaNet layers have no keys or values.

\noindent\textbf{Layer sharing for the prompt.}
After placement, the prefill of the answer prompt dominates the time to answer. We observe that the deepest attention layers contribute little to the answer (\cref{fig:memory}b). The prompt tokens therefore pass only through layers $0$ to $h$, and every attention layer $\ell > h$ reuses the KV cache of the last attention layer $h^\star \le h$, while the last token passes through all layers. This amounts to cross-layer KV sharing~\cite{brandon2024cla,sun2024yoco}, applied at inference time without training and only to the question prompt.

\subsection{Learning when to speak}
\label{sec:timing}

A proactive assistant decides at every chunk whether to speak. Every wrong decision reaches the user as a false alert, a repeat, or a missed event. We analyze the timing errors that supervised training leaves in $\pi_0$ (\cref{sec:prelim}) and correct them in two stages, whose checkpoints we denote by $\pi_1, \pi_2, \dots$.

\begin{table*}[t]
\centering
\setlength{\tabcolsep}{3pt}
\renewcommand{\arraystretch}{0.92}   
\def\grp#1#2{\multirow{#1}{*}{\rotatebox[origin=c]{90}{\footnotesize\itshape\shortstack{#2}}}}
\def\tbh#1{\begin{tabular}[b]{@{}c@{}}#1\end{tabular}}
\def\tabicon#1{\raisebox{-0.15em}{\includegraphics[scale=0.95]{figures/icon_#1.pdf}}}
\def\dashrule{\noalign{\vskip -6.7pt}\multicolumn{15}{@{}l@{}}{\xleaders\hbox to 3.5pt{\hss\vrule height 0.25pt depth 0.25pt width 2pt\hss}\hskip 0pt plus 1filll\kern0pt}\\[-0.8pt]}
\resizebox{\textwidth}{!}{%
\begin{tabular}{@{}c@{\hspace{5pt}}l c cccccc@{\hspace{12pt}}ccccc c}
\toprule
& & & \multicolumn{6}{c@{\hspace{12pt}}}{\raisebox{0.15em}{\tabicon{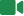}}\,Perception and \tabicon{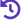}\,Memory} & \multicolumn{5}{@{}c}{\tabicon{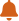}\,Proactive} & \\
\cmidrule(lr{11.5pt}){4-9} \cmidrule(l{0pt}r){10-14}
& Model & Params & \tbh{OVO-\\Bench} & \tbh{Streaming\\Bench} & \tbh{Stream\\Bench} & \tbh{ODV-\\Bench} & \tbh{Twin\\Past} & Avg. & \tbh{OVO-\\Timing} & \tbh{OmniMMI-\\PA} & \tbh{Proactive\\VQA} & \tbh{LivePro\\Bench} & Avg. & Latency (s)\,$\downarrow$  \\
\midrule
\grp{2}{\strut Closed\\\strut source} & GPT-5.4$^\bigstar$~\cite{openai2026gpt54} & -- & 56.0 & 78.8 & 73.6 & 64.1 & 75.0 & 69.5 & 15.0 & 28.5 & 60.8 & 37.1 & 35.4 & 7.32  \\[2.5pt]
& Gemini-3.1-Pro$^\bigstar$~\cite{google2026gemini31} & -- & 69.7 & 85.2 & 60.3 & 63.4 & 85.0 & 72.7 & 26.8 & 48.5 & 53.7 & 39.3 & 42.1 & 5.74  \\
\midrule
\grp{2}{\strut Params\\\strut $>$\,10B} & MOSS-VL-Realtime~\cite{wang2026mossvl} & 11B & 70.2 & 82.9 & 49.7 & 63.9 & 59.3 & 65.2 & 38.5 & 66.0 & 47.2 & 31.6 & 45.8 & 5.99  \\[2.5pt]
& JoyAI-VL~\cite{yao2026joyaivl} & 8B+4B & 58.5 & 85.4 & 65.0 & 68.6 & 61.4 & 67.8 & 20.0 & 16.0 & 29.6 & 41.0 & 26.7 & 3.65  \\
\midrule
\grp{10}{Params $\leq$\,9B} & OASIS$^\bigstar$~\cite{liang2026oasis} & 8B+0.6B & 61.8 & 78.2 & 62.1 & 53.8 & 58.7 & 62.9 & 23.1 & 53.0 & 51.2 & 44.8 & 43.0 & 9.65  \\
& VideoLLM-online~\cite{chen2024videollmonline} & 8B & 14.5 & 36.0 & 56.4 & 16.6 & 40.9 & 32.9 & 6.9 & 0.5 & 23.6 & 1.1 & 8.0 & 3.14  \\
& Flash-VStream$^\bigstar$~\cite{zhang2025flashvstream} & 7B & 50.3 & 74.5 & 48.3 & 53.6 & 53.7 & 56.1 & 12.3 & 16.5 & 46.3 & 23.2 & 24.6 & 0.96  \\
& TimeChat-Online$^\bigstar$~\cite{yao2025timechatonline} & 7B & 47.6 & 75.4 & 55.6 & 47.2 & 59.9 & 57.1 & 9.7 & 42.0 & 33.0 & 13.5 & 24.6 & 12.22  \\
& StreamForest$^\bigstar$~\cite{zeng2025streamforest} & 7B & 55.6 & 77.3 & 56.9 & 59.9 & 63.1 & 62.6 & 18.6 & 47.0 & 43.2 & 30.1 & 34.7 & 7.37  \\
& ReKV$^\bigstar$~\cite{di2025rekv} & 7B & 50.5 & 69.2 & 46.0 & 54.0 & 56.7 & 55.3 & 15.5 & 46.0 & 41.9 & 29.4 & 33.2 & 3.00 \\
& DeltaS$^\bigstar$~\cite{kwon2026deltas} & 9B & 58.4 & 80.2 & 51.0 & 58.0 & 49.0 & 59.3 & 12.8 & 20.0 & 21.9 & 17.0 & 17.9 & 3.02 \\
& M4~\cite{wang2025omnimmi} & 7B & 42.8 & 58.4 & 51.0 & 45.4 & 52.7 & 50.1 & 7.1 & 25.5 & 26.1 & 5.3 & 16.0 & 2.36 \\
& AURA~\cite{lu2026aura} & 8B & 65.3 & 83.2 & 58.4 & 58.3 & 61.3 & 65.3 & 11.1 & 37.5 & 30.8 & 40.7 & 30.0 & 0.96  \\
& Em-Garde~\cite{zheng2026emgarde} & 7B+2B & 50.3 & 76.7 & 49.4 & 47.7 & 47.3 & 54.3 & 31.0 & 9.5 & 40.0 & 18.3 & 24.7 & 2.70  \\
\midrule
& Mage-VL~\cite{yang2026magevl} & 4B & 58.5 & 82.1 & 36.4 & 64.1 & 40.9 & 56.4 & 21.5 & 5.5 & 33.9 & 18.6 & 19.9 & 1.54  \\
& MMDuet2~\cite{wang2025mmduet2} & 3B & 46.9 & 70.0 & 48.2 & 45.9 & 57.4 & 53.7 & 21.7 & 49.5 & 40.7 & 31.7 & 35.9 & 9.12  \\
& Streamo~\cite{xia2025streamo} & 3B & 52.3 & 75.8 & 23.8 & 15.8 & 25.9 & 38.7 & 23.2 & 30.0 & 29.1 & 15.9 & 24.6 & 11.9  \\
& InfiniteVL$^\bigstar$~\cite{tao2025infinitevl} & 4B & 46.1 & 64.6 & 54.3 & 36.5 & 47.1 & 49.7 & 8.1 & 2.0 & 47.3 & 6.0 & 15.9 & 3.83  \\
& StreamTTT$^\bigstar$~\cite{chen2026streamttt} & 4B & 62.1 & 81.3 & 47.8 & 55.7 & 48.6 & 59.1 & 13.9 & 21.5 & \textbf{48.5} & 30.4 & 28.6 & 2.95  \\
& Qwen3-VL~\cite{bai2025qwen3vl} & 4B & 58.8 & 81.8 & 53.3 & 57.6 & 45.9 & 59.5 & 29.4 & 41.5 & 34.3 & 42.5 & 36.9 & 6.05  \\
& Qwen3.5-0.8B~\cite{qwen2026qwen35} & 0.8B & 53.5 & 76.0 & 45.6 & 49.5 & 44.4 & 53.8 & 12.2 & 15.5 & 21.0 & 17.0 & 16.4 & 1.91 \\
& Qwen3.5-2B~\cite{qwen2026qwen35} & 2B & 54.6 & 78.5 & 47.6 & 47.0 & 45.0 & 54.5 & 14.5 & 19.0 & 24.0 & 21.0 & 19.6 & 2.68 \\
& OneStreamer~\cite{zeng2026onestreamer} & 4B & 72.2 & 86.8 & 51.9 & 71.3 & 55.4 & 67.5 & 40.1 & 49.5 & 47.5 & 58.9 & 49.0 & 9.02  \\
\rowcolor[HTML]{E6EEF8}
\cellcolor{white} & \method-4B & 4B & \textbf{72.6} & \textbf{87.3} & \textbf{55.6} & \textbf{76.5} & \textbf{60.0} & \textbf{70.4} & \textbf{47.6} & \textbf{61.5} & 46.1 & \textbf{61.7} & \textbf{54.2} & 1.64  \\
\rowcolor[HTML]{E6EEF8}
\cellcolor{white} & \method-2B & 2B & 66.5 & 84.1 & 54.8 & 64.5 & 57.3 & 65.4 & 35.4 & 60.0 & 43.3 & 50.1 & 47.2 & 0.97  \\
\rowcolor[HTML]{E6EEF8}
\cellcolor{white}\grp{-12}{Params $\leq$\,4B} & \method-0.8B & 0.8B & 63.4 & 79.8 & 53.3 & 55.3 & 53.6 & 61.1 & 26.4 & 50.0 & 40.0 & 44.2 & 40.2 & \textbf{0.85}  \\
\bottomrule
 \end{tabular}}
\par\vspace{3pt}{\footnotesize\raggedright
$^\bigstar$Proactive cells by polling: every second, we ask the model whether to respond.\quad
\textbf{Bold}: best among models with at most 4B parameters.\par}
\vspace{-4pt}
\caption{\textbf{Comparison with streaming LLMs.}
\method-4B has the best average of the open models in both benchmark groups and answers 5.5$\times$ faster than OneStreamer-4B. Latency runs from a question to the end of its answer, on an AMD MI210 for open models.}
\label{tab:sota}
\vspace{-1.0em}
\end{table*}


\noindent\textbf{Timing errors.}
On proactive benchmarks~\cite{zheng2026emgarde,wang2025omnimmi}, $\pi_0$ makes three timing errors.
(i)~\textit{It keeps answering after the event is over}, with 0.90 such answers per OVO-Timing question on average. Almost every proactive training record (98.8\%) ends at its last answer, so the model does not learn what to do once it has answered. (ii)~\textit{It answers early}. Its first answer comes before the event on 44.2\% of OVO-Timing questions. (iii)~\textit{One early answer derails it.} On our validation records, it catches 60.8\% of events when its history contains no early answer, but 36.8\% when it contains one. We attribute errors (ii) and (iii) to off-policy training. The training records are built from labels, not generated by the model, so it does not learn to correct its mistakes. This is known as exposure bias~\cite{bengio2015scheduled}, in which the histories seen in training differ from those the model creates at test time. Timing correction targets the first cause with labels (Stage~1) and the second with training on corrected trajectories from the model (Stage~2).

\noindent\textbf{Stage 1: learning to stay silent after the answer.}
We append up to $K$ \tok{Silence} steps after the last answer of each proactive training record. We continue training $\pi_0$ with the SFT loss on these records, which yields $\pi_1$. 

\noindent\textbf{Stage 2: iterative on-policy correction.}
To address exposure bias, we train on trajectories that contain the model's mistakes. We train in rounds starting from $\pi_1$, and each round has three phases (\cref{fig:training}b).
(1) We generate trajectories with the current policy $\pi_k$ on our training videos to fill a training data buffer. (2) A response counts as on time if it falls inside the \emph{tolerance window} $[t^\ast{-}\epsilon,\, t^\ast{+}\epsilon]$, where $t^\ast$ is the ground truth time. We replace the labels of early or late answers with the silent state labeled at that step (\tok{Silence} or \tok{Standby}). Early or late answers stay in the history of the corrected trajectory $\tilde s$, so the loss at later steps $t$ is conditioned on the model's mistakes. A model answer inside the tolerance window is not penalized. Instead, we remove it from the history and place the labeled answer at $t^\ast$. These labeled answer steps form $\mathcal{R}^\ast$, and the steps of wrong answers form $\mathcal{E}$. (3) We train $\pi_{k+1}$ from $\pi_k$ on the corrected trajectories with
\begin{equation}
\begin{split}
    \mathcal{L}(\theta) = &-\tfrac{1}{|\mathcal{T}|}\sum\nolimits_{t \in \mathcal{T}} \log \pi_\theta\big(c_t \mid \tilde s_{<t}, u_t\big) \\
    &+ \tfrac{\lambda}{|\mathcal{N}|} \sum\nolimits_{t \in \mathcal{N}} \KL\big(\pi_{\mathrm{ref}}(\cdot \mid \tilde s_{<t}, u_t) \,\|\, \pi_\theta(\cdot \mid \tilde s_{<t}, u_t)\big).
\end{split}
\label{eq:correction}
\end{equation}
The first term places a target only on the corrected labels or answers in the tolerance window, $\mathcal{T} = \mathcal{E} \cup \mathcal{R}^\ast$. The target $c_t$ is the silent state at a wrong answer and the labeled answer at a step in $\mathcal{R}^\ast$. On every other step whose label is silence, $\mathcal{N}$, the second term keeps the model close to $\pi_{\mathrm{ref}}$, a frozen copy of $\pi_k$. These corrections need no extra annotation, since the labeled event time already gives the correct action, and they relabel only the wrong answers. Our KL term pulls only the other silence steps toward the model itself, while on-policy distillation~\cite{agarwal2024gkd} follows a separate teacher at every token. Labeling every step instead~\cite{ross2011dagger} makes the model miss far more alerts (\cref{tab:timing}). We apply rank-64 LoRA adapters~\cite{hu2022lora} for both stages so that caption and answer modes remain intact. The buffer keeps the corrected trajectories of every round, and every training batch is sampled from it. After each round, we merge the LoRA weights into the model, which then generates the trajectories of the next round.

\section{Experiments}
\label{sec:exp}
\vspace{-0.5em}

\noindent\textbf{Models.}
All models stream in one-second chunks (\cref{sec:prelim}), with $f{=}1$ frame per chunk and a window of $W{=}32$ chunks. \method-0.8B and -2B start from Qwen3.5~\cite{qwen2026qwen35}, and \method-4B from Qwen3-VL-4B~\cite{bai2025qwen3vl}. We curate our training data with 970k samples from OneStreamer-1M~\cite{zeng2026onestreamer} and 70k from LLaVA-Video~\cite{zhang2025llavavideo}. For proactive, Stage~1 uses 3k of these records, and the rounds of Stage~2 roll the model out on these records and on 750 new ones. Stage~1 appends up to $K{=}30$ silence steps. Stage~2 uses a tolerance window of $\epsilon{=}2$ steps. The default KL weight is $\lambda{=}1$. We tune all thresholds on validation records, and the supplementary material sweeps them and lists the remaining settings.\\
\noindent\textbf{Benchmarks.}
For perception, we use OVO-Bench~\cite{li2025ovobench}, StreamingBench real-time~\cite{streamingbench}, and ODV-Bench~\cite{zeng2025streamforest}. For memory, we use StreamBench~\cite{xiong2025streamchat} and TwinPast~\cite{yang2026twinpast}.  For proactive, we use OVO-Timing (timing-F1 on the forward tasks of OVO-Bench~\cite{zheng2026emgarde,zeng2026onestreamer}), OmniMMI proactive alerting~\cite{wang2025omnimmi}, ProactiveVideoQA~\cite{wang2025proactivevideoqa}, and LiveProBench~\cite{du2026liveprobench}.  Judges, metric settings, and decoding are in the supplementary material. We measure \emph{question latency} as the time from the question to the last answer token. Phone results use a Swift port of \method-0.8B running on MLX in bf16 on an iPhone~17~Pro. On the phone, the model answers from the stream context with its silence tokens dropped.

\section{Results}\label{sec:results}
\subsection{Comparison with streaming video LLMs}
\label{sec:exp_sota}

\noindent\textbf{Perception and memory.}
\Cref{tab:sota} compares \method with streaming LLMs. \method-4B is the most accurate open model on average. It is 2.9\% more accurate than OneStreamer-4B\footnote{Across 3 runs, scores vary by $\pm$0.2\%, up to $\pm$0.4\% on TwinPast.} and answers 5.5$\times$ faster (\cref{fig:teaser}). Larger models such as StreamForest and AURA do better on TwinPast and StreamBench, which ask about the past. However, \method-4B beats both of them on OVO-Bench by at least 7.3\%. Our smaller models stay accurate while being much faster. \method-2B is more accurate on average than every 7B streaming model and answers in under a second. \method-0.8B is the fastest model in \cref{tab:sota} and trails the best 7B model by less than 2\%. This suggests that what a small model keeps and retrieves matters as much as its size. \method-2B beats DeltaS~\cite{kwon2026deltas} on StreamingBench by 3.9\%, although DeltaS is a 9B hybrid model.\\
\noindent\textbf{Proactive response.}
\method-4B is again the most accurate open model on average. It is 5.2\% more accurate than OneStreamer-4B and processes the stream 3.1$\times$ faster (\cref{fig:teaser}). OneStreamer-4B falls behind real time, while our models need at most half a second for each second of video. Our lead is largest on OVO-Timing and OmniMMI. \method-4B beats every model on OVO-Timing and every model of up to 4B on OmniMMI. ProactiveVideoQA is the exception. Its metric ignores answers outside the reply windows, so it rewards models that answer more often. OneStreamer answers almost twice as often as \method-4B there and scores slightly higher. The smaller models also hold up. \method-0.8B is more accurate than the larger MMDuet2 and processes the stream 10.5$\times$ faster.

\begin{table}[t]
\centering
\resizebox{\linewidth}{!}{%
\begin{tabular}{l cccc cc}
\toprule
& OVO & SB & StB & TP & Speed\,$\uparrow$ & Time\,$\downarrow$ \\
\midrule
0.8B, rebuilt every chunk & 63.3 & \textbf{80.1} & 49.7 & 47.7 & 1.85$\times$ & 2.50 \\
\quad + cached context & 63.3 & 79.8 & 49.2 & 48.7 & 4.80$\times$ & 2.09 \\
\quad + KV memory retrieval & 62.9 & 79.4 & 54.0 & 53.6 & \textbf{4.83$\times$} & 2.33 \\
\quad + 640$\times$360 frames & 62.3 & 78.8 & \textbf{54.5} & 53.6 & 4.61$\times$ & 1.11 \\
\rowcolor[HTML]{E6EEF8} \quad + 4-bit stored KV cache & \textbf{63.4} & 79.8 & 53.3 & \textbf{53.6} & 4.61$\times$ & \textbf{0.85 }\\
\bottomrule
\end{tabular}}
\vspace{-0.7em}
\caption{\textbf{Building \method-0.8B.} Each row adds one change to the row above. OVO is OVO-Bench, SB StreamingBench real-time, StB StreamBench, and TP TwinPast.}
\label{tab:buildup}
\vspace{-1.0em}
\end{table}

\noindent\textbf{Streaming KV Cache.} \Cref{tab:buildup} ablates our components on \method-0.8B. Caching the context keeps the accuracy of rebuilding it and streams 2.6$\times$ faster. This is because each step encodes only the new frames instead of the whole window. Retrieving evicted chunks adds a little time to the answer. Lower-resolution frames and 4-bit storage more than recover this time. Overall, \method-0.8B answers 2.9$\times$ faster than with a rebuilt context. It is also more accurate on the benchmarks about the past.

\begin{figure}[!ht]
\centering
\includegraphics[width=\linewidth]{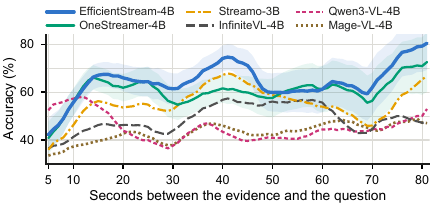}  %
\vspace{-1.7em}
\caption{\textbf{Older evidence separates the 4B models on TwinPast.}}
\label{fig:twinpast_gap}
\vspace{-1.0em}
\end{figure}

\begin{figure*}[t]
\centering
\begin{minipage}[t]{0.615\textwidth}
\vspace{0pt}
\centering
\includegraphics[width=\linewidth]{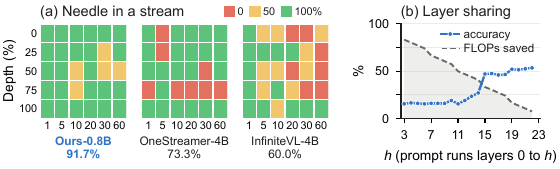}  
\vspace{-1.5em}
\caption{\textbf{The KV memory retrieves the past, even an hour into the stream.} (a)~Needle accuracy at each depth of streams from 1 to 60 minutes. (b)~The answer prompt can stop at layer $h{=}19$ of 24 without losing accuracy on 200 memory questions.}
\label{fig:memory}
\end{minipage}\hfill
\begin{minipage}[t]{0.36\textwidth}
\vspace{0pt}
\centering
\renewcommand{\arraystretch}{0.9}
\setlength{\tabcolsep}{3.5pt}
\resizebox{\linewidth}{!}{%
\begin{tabular}{l cc cc}
\toprule
Retrieval score & StB & TP & Hit & Time\,$\downarrow$ \\
\midrule
Recent window only & 49.4 & 48.9 & -- & \textbf{0.74} \\
Random 32 seconds & 50.2 & 49.6 & 30 & 0.84 \\
Recency only & 50.6 & 50.1 & 38 & 0.84 \\
Similarity & 52.4 & 52.5 & 78 & 0.85 \\
\quad + sharpness & 52.9 & 53.1 & 81 & 0.85 \\
\quad + recency & 52.8 & 52.9 & 82 & 0.85 \\
\rowcolor[HTML]{E6EEF8} \quad + sharpness + recency & 53.3 & \textbf{53.6} & 84 & 0.85 \\
\midrule
All stored keys~\cite{di2025rekv} & \textbf{53.5} & 53.4 & \textbf{95} & 7.05 \\
\bottomrule
\end{tabular}}
\vspace{-0.6em}
\captionof{table}{\textbf{Retrieval scores on \method-0.8B.} Indented rows add terms to similarity. Hit is the share of questions whose evidence chunk is retrieved.}
\label{tab:retrieval}
\end{minipage}
\vspace{-1.0em}
\end{figure*}

\noindent\textbf{KV Cache Memory.} Retrieval helps only when the answer lies in the past. Since StreamBench and TwinPast~\cite{yang2026twinpast} benchmarks ask about old events, the retrieval helps on them by up to 4.9\%. For perception benchmarks like OVO-Bench and StreamingBench, they mainly ask about the present events, and hence they barely change (\cref{tab:buildup}). The benefit grows with the age of the evidence (\cref{fig:twinpast_gap}). Qwen3-VL-4B is the most accurate model when the evidence is a few seconds old. It falls behind once the evidence is older than 16\,s. In contrast, \method-4B leads OneStreamer-4B by 7.2\% on evidence that is 17 to 44\,s old. The same holds on streams of up to an hour (\cref{fig:memory}a). On the longest streams, \method-0.8B finds three times as many needles as InfiniteVL-4B. InfiniteVL-4B compresses the past into a fixed-size state that fades as the stream grows. We instead keep the exact keys and values of every chunk. Retrieval must also be fast. Prior methods encode the retrieved frames again or score every stored key against the question~\cite{di2025rekv}. We instead compare the question with one embedding per chunk and load only the selected blocks, which makes retrieval over 50$\times$ cheaper. Matching the question to each chunk does most of the work, and the sharpness and recency terms add a few more hits (\cref{tab:retrieval}).\footnote{The supplementary material reports accuracy, storage and retrieval time per stream length, and sweeps over top-$p$ and chunk spacing.} Scoring every stored key~\cite{di2025rekv} finds more evidence, yet it is no more accurate and answers 8$\times$ slower.\\
\noindent\textbf{Layer sharing and 4-bit storage.}
The remaining cost is the prefill of the answer prompt (\cref{sec:memory}). Its deepest layers are redundant (\cref{fig:memory}b). Accuracy collapses when the prompt stops in the middle of the network but recovers in the last layers. Hence the last layers refine the prompt rather than build it. Sharing these layers cuts the time to answer by about 15\% without losing accuracy. The stored blocks tolerate 4 bits. Following KIVI~\cite{liu2024kivi}, we quantize keys per channel to isolate their outlier channels. This cuts the storage to a quarter with little change in accuracy (\cref{tab:buildup}).

\subsection{Streaming on a phone}
\label{sec:exp_phone}

\begin{table}[t]
\centering
\def\tth#1{\begin{tabular}[b]{@{}c@{}}#1\end{tabular}}
\resizebox{\linewidth}{!}{%
\begin{tabular}{l ccccc}
\toprule
& \tth{TwinPast\\$\uparrow$} & \tth{Answer\\(s)\,$\downarrow$} & \tth{Power\\(W)\,$\downarrow$} & \tth{Battery\\(\%/h)\,$\downarrow$} & \tth{Peak\\($^\circ$C)\,$\downarrow$} \\
\midrule
Streamo-3B~\cite{xia2025streamo} & 23.7 & 315 & 4.51 & 27.0 & 48.3 \\
MMDuet2-3B~\cite{wang2025mmduet2} & 49.1 & 137 & 4.02 & 23.0 & 48.1 \\
ReKV-0.5B~\cite{di2025rekv} & 48.0 & 1.62 & 4.87 & 27.7 & 47.3 \\
Ours, OneStreamer~\cite{zeng2026onestreamer} & 41.0 & 6.54 & 2.56 & 13.8 & 40.0 \\
\rowcolor[HTML]{E6EEF8} \textbf{Ours} & \textbf{51.0} & \textbf{0.33} & \textbf{1.48} & \textbf{7.9} & \textbf{32.9} \\
\bottomrule
\end{tabular}}
\vspace{-0.7em}
\caption{\textbf{One hour of live video on an iPhone~17~Pro.}}
\label{tab:phone}
\vspace{-1.2em}
\end{table}

We now ask whether \method-0.8B runs in real time on a phone and what it costs in battery and heat. We stream one hour of live video on an iPhone~17~Pro running on battery (\cref{tab:phone}). Every model runs fully on the device without network calls. Power is the whole-device draw from the battery gauge with the screen on, so it includes every step from video decoding to the display. All methods are measured this way on the same phone, and the supplementary material gives the full protocol. Streamo-3B~\cite{xia2025streamo} answers minutes after the question. As a closer baseline, we run our weights with the protocol of OneStreamer~\cite{zeng2026onestreamer}. Our time per update stays flat over the hour. Our context window bounds the cache and evicted chunks go to flash storage. Our setup and the OneStreamer protocol differ most once a question arrives. OneStreamer rebuilds its prompt with the whole caption memory after every question, so its TTFT grows over the hour. In contrast, our caption memory is ready before the question arrives. It changes only when the model writes a caption, so the phone encodes it while watching the video stream. When a question arrives, we only add the retrieved blocks and encode the question, so our TTFT stays flat. Both run the same weights, so their difference in power comes only from how long the processor is busy. A full charge therefore lasts 1.7$\times$ longer with our setup. The phone also stays in its nominal thermal state for the whole hour, while OneStreamer heats into the elevated state within twenty minutes.

\subsection{Timing correction}
\label{sec:exp_timing}

\begin{table}[t]
\centering
\setlength{\tabcolsep}{3pt}
\def\tth#1{\begin{tabular}[b]{@{}c@{}}#1\end{tabular}}
\def\grp#1#2{\multirow{#1}{*}{\rotatebox[origin=c]{90}{\footnotesize\itshape #2}}}
\resizebox{\linewidth}{!}{%
\begin{tabular}{@{}c@{\hspace{4pt}}l cc ccc}
\toprule
& & \multicolumn{2}{c}{Accuracy $\uparrow$} & \multicolumn{3}{c}{Timing errors $\downarrow$} \\
\cmidrule(lr){3-4} \cmidrule(lr){5-7}
& Training (4B) & \tth{OVO-\\Timing} & \tth{Omni-\\MMI} & \tth{Late\\answers} & \tth{Early\\answers} & \tth{Missed\\alerts} \\
\midrule
& SFT model $\pi_0$ & 39.8 & 53.5 & 0.90 & 44.2 & 12.0 \\
& + Stage 1, silence after answers & 41.6 & 58.5 & 0.56 & 45.3 & \textbf{9.5} \\
\rowcolor[HTML]{E6EEF8}
\cellcolor{white}\grp{-3}{Our recipe} & + Stage 2, silence on wrong answers & \textbf{47.6} & \textbf{61.5} & \textbf{0.34} & \textbf{38.7} & 11.5 \\
\midrule
\grp{4}{Alternatives} & $\pi_0$ + higher confidence threshold & 41.5 & 53.0 & 0.65 & 29.1 & 15.0 \\
& $\pi_0$ + GRPO (2$\times$ GPU-hours) & 42.7 & 53.0 & 0.49 & 36.3 & 31.0 \\
& Extended SFT, no added silence & 41.2 & 58.5 & 1.17 & 47.1 & 9.0 \\
& Stage 2, hard targets instead of KL & 43.1 & 50.5 & 0.32 & 34.9 & 35.5 \\
\bottomrule
\end{tabular}}
\vspace{-0.7em}
\caption{\textbf{What each part of timing correction fixes.} Late and early answers are on OVO-Timing. Missed alerts are the \% of OmniMMI clips without an alert.}
\label{tab:timing}
\vspace{-1.0em}
\end{table}

\noindent\textbf{Fewer false alerts and repeats.}
\Cref{tab:timing} tracks our 4B model through the training stages. Timing correction targets the two errors that add answers. Early answers act as false alerts, and late answers repeat an answer. Stage~1 cuts late answers. It adds silence after every answer, so the model learns to stop. Extended SFT on the same records without this silence makes late answers worse. Stage~2 cuts early answers. It runs the model on the training streams, finds each answer that came too early, and replaces it with silence. Labeled records contain no early answers to correct, so further SFT on them does not reduce early answers. With new records, a second round adds 4.2\% on OVO-Timing (\cref{fig:training}c), and even on the same data and training steps, two rounds beat one by 2.4\%. Overall, the two stages improve OVO-Timing and OmniMMI by up to 8\%, and the model answers less often without missing more alerts. The dropped answers are thus redundant work, so removing them makes the model both more accurate and cheaper to run. These gains hold at all three model sizes and reach up to 18.5\% for the smaller models (supplementary material).

\noindent\textbf{Targeted correction keeps the alerts.}
A simpler way to remove early answers is to make the model speak less. Raising the confidence that $\pi_0$ needs before it answers~\cite{chen2024videollmonline} removes even more early answers than timing correction, but it also suppresses answers to real events, so OVO-Timing barely improves. Replacing the KL term with hard targets on every step fails for a similar reason. Most steps hold no event, so almost all of these targets are silence, and the cheapest way to lower the loss is to stay silent everywhere. The model then leaves $3\times$ as many OmniMMI clips without an alert as $\pi_0$. In contrast, the KL term keeps every uncorrected step close to $\pi_k$, so timing correction removes early answers while it keeps the alerts.

\noindent\textbf{Reinforcement learning gains less.}
GRPO~\cite{shao2024deepseekmath} also learns from the model's rollouts, but from a reward instead of corrected labels. MMDuet2~\cite{wang2025mmduet2} uses it to tune proactive timing. We train $\pi_0$ with GRPO and a reward that scores the answers around each event as OVO-Timing does, which favors GRPO (supplementary material). GRPO uses 3$\times$ the rollouts and 2$\times$ the GPU-hours. Yet it gains less than half as much as timing correction on OVO-Timing and does not improve OmniMMI. Most steps hold no event. GRPO therefore mostly learns to answer less, just as hard silence targets do. A single reward for all steps around an event does not say which decision was wrong. Each correction instead names the step to change.
\section{Conclusion}
\label{sec:conclusion}

We presented \method, a streaming video LLM that avoids redundant work. It caches its context instead of rebuilding it at every step and, in hybrid models, evicts old chunks only from the attention layers. A question about the past places their keys and values back without re-encoding any frame. Timing correction extends training streams past the answer and trains on the model's corrected rollouts, reducing early and repeated answers. These set a new accuracy--latency frontier among streaming video LLMs and let a 0.8B model stream live video on a phone for an hour, showing that a proactive video assistant can run entirely on the device.

\section*{Acknowledgements}
This work was supported by a Google Gemini Academic Program Award.

\section*{LLM Usage Statement}
We used LLMs to curate the charts in the paper. All other content is written, reviewed, and proofread by the authors. Additionally, we used Claude to draft some parts of our code and create the application on the mobile phone.

{
    \small
    \bibliographystyle{ieeenat_fullname}
    \bibliography{main}
}

\clearpage
\maketitlesupplementary

This supplementary material adds ablations and a step-by-step description of the streaming cache and the KV memory (\cref{sec:supp_ablations,sec:supp_cache,sec:supp_profile,sec:supp_retrieval,sec:supp_window}), the full setups of timing correction and of the GRPO baseline (\cref{sec:supp_timing,sec:supp_correction,sec:supp_rl}), and the protocol of the phone runs, implementation details and prompts (\cref{sec:supp_phone,sec:supp_impl,sec:supp_prompt}). It then breaks the main results down by task, details how each baseline was run, and ends with limitations (\cref{sec:supp_tasks,sec:supp_polling,sec:supp_closed,sec:supp_alerts,sec:supp_lead,sec:supp_qual,sec:supp_limits}). Our main algorithms are described in \Cref{alg:supp_step,alg:supp_answer}. 

\section{Ablations of the Stream and the Memory}
\label{sec:supp_ablations}

\Cref{tab:supp_abl_stream,tab:supp_abl_mem} change one setting at a time from an alternative to ours and keep the others as in \cref{tab:supp_impl}. Each number is the gain of our setting over the alternative.
Both settings of a comparison run on the same GPUs. On perception, the 8, 16 and 64\,s windows, 2\,fps, other frame sizes and appended positions all score lower than our setting on OVO-Bench and StreamingBench. The high-resolution newest chunk adds 3.5\% on the real-time part of OVO-Bench and 5.8\% on questions asked after 10 minutes. Settings that give the model more frames or pixels are also slower. Frames of 922k pixels answer 3.16$\times$ slower, 4\,fps 1.90$\times$ slower and a 64\,s window 1.72$\times$ slower. On the memory benchmarks, retrieval brings the largest gains (\cref{tab:retrieval}), and without the caption memory TwinPast drops by 2.4\% at 0.8B and 1.3\% at 2B. Four-bit blocks take half the storage of 8-bit blocks and a quarter of 16-bit ones with little change in accuracy. Quantization at 2 bits loses 3.9\% and 1.6\% on TwinPast.

\begin{table*}[!tp]
\centering
\small
\setlength{\tabcolsep}{4pt}
{\renewcommand{\arraystretch}{1.17}\begin{tabular}[t]{@{}ll cccc@{}}
\toprule
\multicolumn{6}{@{}l}{(a) OVO-Bench and StreamingBench, gain of \method-0.8B (\%)} \\
\midrule
Setting & Alternative $\to$ ours & OVO & RT & SB & Long \\
\midrule
Window & 8 $\to$ 32\,s & \cellcolor[HTML]{C8EACE}+1.3 & \cellcolor[HTML]{DFF3E3}+0.3 & \cellcolor[HTML]{CCEBD2}+1.1 & \cellcolor[HTML]{DCF1E0}+0.4 \\
 & 16 $\to$ 32\,s & \cellcolor[HTML]{CEECD3}+1.0 & \cellcolor[HTML]{DFF3E3}+0.3 & \cellcolor[HTML]{D0EDD5}+0.9 & \cellcolor[HTML]{BEE6C5}+1.9 \\
 & 64 $\to$ 32\,s & \cellcolor[HTML]{D0EDD5}+0.9 & \cellcolor[HTML]{AFE0B9}+2.9 & \cellcolor[HTML]{D2EDD7}+0.8 & \cellcolor[HTML]{D2EDD7}+0.8 \\
Frame rate & 2 $\to$ 1\,fps & \cellcolor[HTML]{D9F0DD}+0.5 & \cellcolor[HTML]{BCE5C4}+2.0 & \cellcolor[HTML]{D9F0DD}+0.5 & \cellcolor[HTML]{A3DBAE}+3.9 \\
\midrule
Newest chunk & 640$\times$360 $\to$ source & \cellcolor[HTML]{C4E8CB}+1.5 & \cellcolor[HTML]{A8DDB2}+3.5 & \cellcolor[HTML]{A9DDB3}+3.4 & \cellcolor[HTML]{8ED39C}+5.8 \\
Frame size & 100k $\to$ 230k pixels & \cellcolor[HTML]{DFF3E3}+0.3 & \cellcolor[HTML]{DFF3E3}+0.3 & \cellcolor[HTML]{CAEAD0}+1.2 & \cellcolor[HTML]{9AD8A6}+4.7 \\
 & 410k $\to$ 230k pixels & \cellcolor[HTML]{DFF3E3}+0.3 & \cellcolor[HTML]{CAEAD0}+1.2 & \cellcolor[HTML]{DFF3E3}+0.3 & \cellcolor[HTML]{BEE6C5}+1.9 \\
 & 922k $\to$ 230k pixels & \cellcolor[HTML]{DCF1E0}+0.4 & \cellcolor[HTML]{CEECD3}+1.0 & \cellcolor[HTML]{D2EDD7}+0.8 & \cellcolor[HTML]{C3E7CA}+1.6 \\
Positions & append $\to$ re-indexed & \cellcolor[HTML]{E7F6EA}+0.1 & \cellcolor[HTML]{DFF3E3}+0.3 & \cellcolor[HTML]{D4EED9}+0.7 & \cellcolor[HTML]{C3E7CA}+1.6 \\
\midrule
Trigger gap & 16 $\to$ 8 chunks & \cellcolor[HTML]{E3F4E6}+0.2 & \cellcolor[HTML]{D2EDD7}+0.8 & \cellcolor[HTML]{E7F6EA}+0.1 & \cellcolor[HTML]{DCF1E0}+0.4 \\
Caption removal & 80 $\to$ 90\% & \cellcolor[HTML]{E7F6EA}+0.1 & \cellcolor[HTML]{E3F4E6}+0.2 & \cellcolor[HTML]{E7F6EA}+0.1 & \cellcolor[HTML]{CAEAD0}+1.2 \\
\bottomrule
\end{tabular}}\hspace{2.5em}
{\renewcommand{\arraystretch}{0.92}\begin{tabular}[t]{@{}lc@{}}
\toprule
\multicolumn{2}{@{}l}{(b) Answer speedup} \\
\midrule
922k pixels & \cellcolor[HTML]{8ED39C}3.16$\times$ \\
4\,fps & \cellcolor[HTML]{B6E3BF}1.90$\times$ \\
64\,s window & \cellcolor[HTML]{BDE5C5}1.72$\times$ \\
410k pixels & \cellcolor[HTML]{CAEAD0}1.45$\times$ \\
trigger gap 4 & \cellcolor[HTML]{D5EFDA}1.25$\times$ \\
no caption removal & \cellcolor[HTML]{D7EFDB}1.22$\times$ \\
64 candidates & \cellcolor[HTML]{DCF1E0}1.15$\times$ \\
no top-$p$ & \cellcolor[HTML]{E0F3E4}1.10$\times$ \\
repeat check 12 & \cellcolor[HTML]{E1F3E4}1.09$\times$ \\
\midrule
\multicolumn{2}{@{}l}{(c) Stream speedup} \\
\midrule
4\,fps & \cellcolor[HTML]{8ED39C}1.49$\times$ \\
922k pixels & \cellcolor[HTML]{B2E1BB}1.23$\times$ \\
2\,fps & \cellcolor[HTML]{CDEBD2}1.09$\times$ \\
410k pixels & \cellcolor[HTML]{CFECD4}1.08$\times$ \\
64\,s window & \cellcolor[HTML]{D2EDD7}1.07$\times$ \\
100k pixels & \cellcolor[HTML]{D4EED9}1.06$\times$ \\
\bottomrule
\end{tabular}}
\caption{\textbf{Settings of \method-0.8B on perception and speed.} Each row switches one setting from an alternative to ours and keeps the rest. Every number is the gain from that switch, and greener cells mark larger gains. (a)~Accuracy gain. RT is the real-time part of OVO-Bench, and Long holds the 257 OVO-Bench and StreamingBench questions asked after 10 minutes of video. (b)~How many times faster our setting answers. (c)~How many times faster our setting streams.}
\label{tab:supp_abl_stream}
\vspace{1.2em}
\begin{tabular}[t]{@{}ll cc@{}}
\toprule
\multicolumn{4}{@{}l}{(a) TwinPast, gain (\%)} \\
\midrule
Setting & Alternative $\to$ ours & 0.8B & 2B \\
\midrule
Window & 8 $\to$ 32\,s & \cellcolor[HTML]{B2E1BB}+2.0 & \cellcolor[HTML]{9BD8A7}+3.4 \\
 & 16 $\to$ 32\,s & \cellcolor[HTML]{AEE0B8}+2.2 & \cellcolor[HTML]{ABDEB5}+2.4 \\
Window, rate & 8\,s, 4\,fps $\to$ 32\,s, 1\,fps$^\dagger$ & \cellcolor[HTML]{B0E0BA}+2.1 & \cellcolor[HTML]{DCF1E0}+0.3 \\
Newest chunk & 640$\times$360 $\to$ source & \cellcolor[HTML]{E0F3E4}+0.2 & \cellcolor[HTML]{DCF1E0}+0.3 \\
Frame size & 100k $\to$ 230k pixels & \cellcolor[HTML]{C0E6C8}+1.3 & \cellcolor[HTML]{C0E6C8}+1.3 \\
Positions & append $\to$ re-indexed & \cellcolor[HTML]{E0F3E4}+0.2 & \cellcolor[HTML]{DCF1E0}+0.3 \\
\midrule
Caption memory & off $\to$ on & \cellcolor[HTML]{ABDEB5}+2.4 & \cellcolor[HTML]{C0E6C8}+1.3 \\
Summary trigger & off $\to$ 0.38 & \cellcolor[HTML]{CFECD4}+0.7 & \cellcolor[HTML]{CFECD4}+0.7 \\
 & 0.50 $\to$ 0.38 & \cellcolor[HTML]{D2EDD7}+0.6 & \cellcolor[HTML]{E6F5E8}+0.1 \\
\midrule
Stored KV & 2 $\to$ 4 bits & \cellcolor[HTML]{94D5A1}+3.9 & \cellcolor[HTML]{BAE4C2}+1.6 \\
Keys, 2 bits & per token $\to$ per channel & \cellcolor[HTML]{DCF1E0}+0.3 & \cellcolor[HTML]{B4E2BD}+1.9 \\
\midrule
Candidates & 8 $\to$ 32 & \cellcolor[HTML]{B8E3C0}+1.7 & \cellcolor[HTML]{BAE4C2}+1.6 \\
 & 16 $\to$ 32 & \cellcolor[HTML]{DCF1E0}+0.3 & \cellcolor[HTML]{E6F5E8}+0.1 \\
Top-$p$ & 0.5 $\to$ 0.9 & \cellcolor[HTML]{B2E1BB}+2.0 & \cellcolor[HTML]{CAEAD0}+0.9 \\
 & 0.7 $\to$ 0.9 & \cellcolor[HTML]{C0E6C8}+1.3 & \cellcolor[HTML]{DCF1E0}+0.3 \\
Recency $\gamma$ & 0.5 $\to$ 1 & \cellcolor[HTML]{E0F3E4}+0.2 & \cellcolor[HTML]{E6F5E8}+0.1 \\
 & 2 $\to$ 1 & \cellcolor[HTML]{AEE0B8}+2.2 & \cellcolor[HTML]{CAEAD0}+0.9 \\
\bottomrule
\end{tabular}\hspace{2.2em}
\begin{tabular}[t]{@{}l@{}}
\begin{tabular}[t]{@{}ll cc@{}}
\toprule
\multicolumn{4}{@{}l}{(b) StreamBench, gain (\%)} \\
\midrule
Setting & Alternative $\to$ ours & 0.8B & 2B \\
\midrule
Attention sink & none $\to$ kept & \cellcolor[HTML]{D4EED9}+0.2 & \cellcolor[HTML]{B4E2BD}+0.7 \\
\midrule
Summary trigger & 0.30 $\to$ 0.38 & \cellcolor[HTML]{B4E2BD}+0.7 & \cellcolor[HTML]{C5E8CC}+0.4 \\
Caption removal & 100 $\to$ 90\% & \cellcolor[HTML]{C5E8CC}+0.4 & \cellcolor[HTML]{D4EED9}+0.2 \\
Repeat check & off $\to$ 6 tokens & \cellcolor[HTML]{D4EED9}+0.2 & \cellcolor[HTML]{C5E8CC}+0.4 \\
\midrule
Sharpness $\beta$ & 1 $\to$ 0.3 & \cellcolor[HTML]{DDF2E1}+0.1 & \cellcolor[HTML]{C5E8CC}+0.4 \\
Spacing & 6 $\to$ 3 chunks & \cellcolor[HTML]{DDF2E1}+0.1 & \cellcolor[HTML]{BFE6C7}+0.5 \\
\bottomrule
\end{tabular}\\[8pt]
\begin{tabular}[t]{@{}ll cc@{}}
\toprule
\multicolumn{4}{@{}l}{(c) Real-time and long questions, 0.8B, gain (\%)} \\
\midrule
Setting & Alternative $\to$ ours & RT & Long \\
\midrule
Summary trigger & 0.30 $\to$ 0.38 & \cellcolor[HTML]{BFE6C6}+0.6 & \cellcolor[HTML]{8ED39C}+1.9 \\
Trigger gap & 4 $\to$ 8 chunks & \cellcolor[HTML]{C4E8CB}+0.5 & \cellcolor[HTML]{B6E2BE}+0.8 \\
Caption removal & off $\to$ 90\% & \cellcolor[HTML]{CAEAD0}+0.4 & \cellcolor[HTML]{B6E2BE}+0.8 \\
\midrule
Keys & per token $\to$ per channel & \cellcolor[HTML]{CAEAD0}+0.4 & \cellcolor[HTML]{B6E2BE}+0.8 \\
Spacing & 1 $\to$ 3 chunks & \cellcolor[HTML]{C4E8CB}+0.5 & \cellcolor[HTML]{B6E2BE}+0.8 \\
 & 6 $\to$ 3 chunks & \cellcolor[HTML]{D0ECD5}+0.3 & \cellcolor[HTML]{B6E2BE}+0.8 \\
\bottomrule
\end{tabular}
\end{tabular}
\caption{\textbf{Settings of \method{} on the memory benchmarks}, as in \cref{tab:supp_abl_stream}. Candidates are the highest-scoring steps that top-$p$ selection starts from. (c)~RT and Long as in \cref{tab:supp_abl_stream}. $^\dagger$At 0.8B, both runs leave out the high-resolution newest chunk and the triggered summaries.}
\label{tab:supp_abl_mem}
\end{table*}

\makeatletter
\@ifundefined{c@algorithm}{\newcounter{algorithm}}{}
\providecommand\theHalgorithm{alg.\arabic{algorithm}}
\makeatother

\begin{figure*}[!tp]
\small
\def\tok#1{\texttt{\footnotesize </#1>}}
\def\K#1{\textbf{#1}}
\def\ac#1{\hfill$\triangleright$~#1}
\def\ai{\hspace*{1.2em}}
\def\n#1{{\footnotesize #1}}
\def\algohead#1#2{\hrule height.8pt\kern2pt\hbox to\linewidth{\strut\refstepcounter{algorithm}\label{#2}\textbf{Algorithm~\thealgorithm}\enspace#1\hfil}\kern2pt\hrule height.4pt\kern2pt}
\def\algoend{\hrule height.8pt}
\def\algobody{\renewcommand\arraystretch{1.08}\begin{tabular}[t]{@{}r@{\hspace{6pt}}>{\raggedright\arraybackslash}p{\dimexpr\linewidth-1.6em\relax}@{}}}
\setlength{\tabcolsep}{0pt}
\begin{tabular}{@{}p{0.485\textwidth}@{\hspace{0.03\textwidth}}p{0.485\textwidth}@{}}
\algohead{One streaming step $t$ in caption mode}{alg:supp_step}
\algobody
\multicolumn{2}{@{}p{\linewidth}@{}}{\K{Require} cache $\mathcal{C}_{t-1}$, caption memory $\mathcal{M}$, KV store $\mathcal{D}$ on disk, index $\mathcal{I}$ on the GPU} \\
\n{1} & $v_t \leftarrow$ features of the $f$ frames of chunk $t$ \ac{source size} \\
\n{2} & roll back chunk $t{-}1$, prefill it at 640$\times$360, keep its features \\
\n{3} & $e_t \leftarrow$ MobileCLIP embedding of the first frame \\
\n{4} & $\mathcal{C} \leftarrow$ prefill $u_t$ on top of $\mathcal{C}_{t-1}$ \ac{new chunk only} \\
\n{5} & \K{if} $\cos(e_{t-1}, e_t) < \kappa$ and no summary in the last 8 chunks \K{then} \\
\n{6} & \ai $a_t \leftarrow$ \tok{Summary} \ac{triggered summary} \\
\n{7} & \K{else} \\
\n{8} & \ai $a_t \leftarrow$ state token decoded by $\pi_\theta$ \\
\n{9} & \K{end if} \\
\n{10} & \K{if} $a_t$ is \tok{Observe} or \tok{Summary} \K{then} \\
\n{11} & \ai $y_t \leftarrow$ its decoded text \\
\n{12} & \ai \K{if} $a_t$ is \tok{Observe} and its first 6 tokens repeat \K{then} \\
\n{13} & \ai\ai roll back $y_t$, $a_t \leftarrow$ \tok{Silence} \ac{repeat check} \\
\n{14} & \ai \K{end if} \\
\n{15} & \ai \K{if} $a_t$ is \tok{Summary} \K{then} drop captions 90\% similar to $y_t$ \\
\n{16} & \ai add $y_t$ to $\mathcal{M}$ \\
\n{17} & \K{end if} \\
\n{18} & \K{if} the window holds more than $W$ chunks \K{then} \\
\n{19} & \ai $\tau \leftarrow t - W$ \\
\n{20} & \ai write $K^\ell_\tau, V^\ell_\tau$, $\ell \in \mathcal{L}_A$, to $\mathcal{D}$ in 4 bits \ac{KIVI~\cite{liu2024kivi}} \\
\n{21} & \ai add $e_\tau$ to $\mathcal{I}$ \\
\n{22} & \ai remove $K^\ell_\tau, V^\ell_\tau$ from $\mathcal{C}$, keep the sink $p$ \ac{$S^\ell$ stays} \\
\n{23} & \ai rotate later keys by $R_{-\Delta}$ \ac{re-indexing} \\
\n{24} & \K{end if} \\
\n{25} & $\mathcal{C}_t \leftarrow \mathcal{C}$ \\
\end{tabular}
&
\algohead{Answering a question $q$ at step $t$}{alg:supp_answer}
\algobody
\multicolumn{2}{@{}p{\linewidth}@{}}{\K{Require} $\mathcal{M}$, $\mathcal{D}$, $\mathcal{I}$ and the kept features $v$ of the window, not the live cache} \\
\multicolumn{2}{@{}p{\linewidth}@{}}{\K{Prefill} runs layers $0$ to $h$, and each attention layer $\ell > h$ reuses the KV of layer $h^\star$} \\
\n{1} & $\psi \leftarrow$ MobileCLIP text embedding $\phi(q)$ \\
\n{2} & \K{for} every stored step $\tau \le t - W$ in $\mathcal{I}$ \K{do} \\
\n{3} & \ai $r_\tau \leftarrow z(\cos(e_\tau, \psi)) + \beta\, z(\log(1{+}\sigma^2_\tau)) + \gamma\, z(\tau)$ \\
\n{4} & \K{end for} \\
\n{5} & $\mathcal{P} \leftarrow$ top 32 steps, at least 3 chunks apart \\
\n{6} & $\mathcal{S} \leftarrow$ smallest subset of $\mathcal{P}$ with softmax mass $0.9$ \ac{top-$p$} \\
\n{7} & $\mathcal{C}' \leftarrow$ new cache with the system prompt and $\mathcal{M}$ \\
\n{8} & \K{for} $\tau \in \mathcal{S}$ in temporal order \K{do} \\
\n{9} & \ai read $K^\ell_\tau, V^\ell_\tau$ from $\mathcal{D}$ and dequantize them \\
\n{10} & \ai rotate the keys by $R_\Delta$ to follow the previous block \\
\n{11} & \ai place them in every $\ell \in \mathcal{L}_A$ of $\mathcal{C}'$ \ac{no prefill} \\
\n{12} & \K{end for} \\
\n{13} & prefill the frames window from $v$, then $q$ \ac{no vision encoder} \\
\n{14} & run the last prompt token through all layers \\
\n{15} & \K{return} the decoded answer \\
\end{tabular}
\\[-5pt]
\algoend & \algoend \\
\end{tabular}
\end{figure*}

\section{Continuous Caching}
\label{sec:supp_cache}

\begin{figure}[!htbp]
    \centering
    \includegraphics[width=\linewidth]{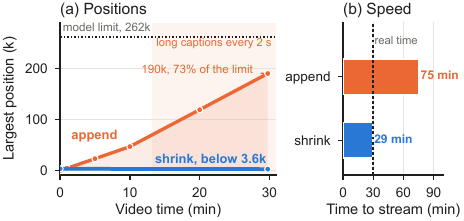}
    \caption{\textbf{Positions in a 30-minute stream} of OneStreamer-4B. (a)~Append positions grow by 74 to 142 per second of video and reach 73\% of the model's limit, while shrink positions stay below 3.6k. (b)~Time to stream the video in each mode.}
    \label{fig:stream}
\end{figure}

\Cref{fig:stream} runs OneStreamer-4B with the continuous cache in both position modes, re-indexed positions (shrink) and the original ones (append), and shows why we prefer shrink mode. In append mode positions grow without bound, and from 13.2 minutes on the model writes near-maximal captions every other second. That 30-minute run took 75 minutes instead of 29.

\section{Where the Time of the Rebuilt Stream Goes}
\label{sec:supp_profile}

\Cref{tab:supp_profile} breaks down one steady-state update of the released OneStreamer-4B stream on an MI210. At 854$\times$480, one second of video takes 1.46\,s, the 1.5$\times$ slowdown in \cref{sec:intro}, and sources of 720p and above take up to 1.78\,s.
Prefill of the rebuilt 32\,s window is half of the cost and is what the continuous cache removes. Generation is a quarter and is unchanged by it.
CPU work, including video decoding, stays below 0.24\,s per second of video even at 2560$\times$1920 or 60\,fps.
Plain Qwen3-VL-4B used as the memory writer produces 128 tokens at every update and needs 10.3\,s per second of video. Trained silence therefore matters as much as the cache.

\begin{table}[!htbp]
\centering
\small
\setlength{\tabcolsep}{2.5pt}
\resizebox{\linewidth}{!}{%
\begin{tabular}{l ccccc c}
\toprule
Source video & Decode & CPU & Vision & Prefill & Gen. & Total \\
\midrule
854$\times$480, 30\,fps & 0.013 & 0.043 & 0.263 & 0.831 & 0.264 & 1.46 \\
1280$\times$720, 60\,fps & 0.034 & 0.056 & 0.264 & 0.850 & 0.511 & 1.77 \\
1920$\times$1440, 30\,fps & 0.055 & 0.093 & 0.258 & 0.823 & 0.503 & 1.78 \\
1920$\times$1080, 60\,fps & 0.075 & 0.064 & 0.268 & 0.870 & 0.443 & 1.77 \\
\bottomrule
\end{tabular}}
\caption{\textbf{One update of the rebuilt stream} (seconds), OneStreamer-4B, steady state with a full 32\,s window of about 7,400 tokens, one worker per MI210. The total includes about 0.05\,s of other work.}
\label{tab:supp_profile}
\end{table}

\section{More Retrieval and Caching Results}
\label{sec:supp_retrieval}

\noindent\textbf{Time to answer with the past.}
\Cref{tab:retrieval_cost} breaks down the time to answer of \method-0.8B with 16 retrieved chunks on both devices. Every question here retrieves 16 chunks, while \cref{tab:retrieval} selects them by top-$p$. On the GPU, encoding the frames again adds 1.67\,s to the time to first token and scoring the stored keys adds 6.10\,s. Our index adds no measurable time, and layer sharing then saves 0.13\,s. With layer sharing, TTFT on the GPU is 3.3$\times$ lower than with re-encoded frames and 8$\times$ lower than with key scoring.

\begin{table}[!htbp]
\centering
\resizebox{\linewidth}{!}{%
\begin{tabular}{l cc cc cc}
\toprule
& & & \multicolumn{2}{c}{MI210} & \multicolumn{2}{c}{iPhone 17 Pro} \\
\cmidrule(lr){4-5} \cmidrule(lr){6-7}
Past chunks & Search & Vision & TTFT & Answer & TTFT & Answer \\
\midrule
Re-encode 16 frames & 11\,ms & 0.45 & +1.67 & +1.68 & +1.61 & +1.58 \\
KV, key scoring~\cite{di2025rekv} & 5.19 & -- & +6.10 & +6.15 & +5.57 & +5.63 \\
KV, index (ours) & 12\,ms & -- & +0.00 & +0.03 & +0.07 & +0.08 \\
\ours \quad + layer sharing & 12\,ms & -- & \textbf{$-$0.13} & \textbf{$-$0.20} & \textbf{$-$0.37} & \textbf{$-$0.34} \\
\bottomrule
\end{tabular}}
\caption{\textbf{Time to answer with the past}, \method-0.8B with 16 retrieved chunks. TTFT and Answer are the seconds added to answering without the past, and Search and Vision are seconds. Our index adds 30\,ms to the answer, whereas encoding the frames again or scoring the stored keys adds 1.7 and 6.2\,s on the GPU.}
\label{tab:retrieval_cost}
\end{table}

\noindent\textbf{Accuracy and cost per stream length.}
\Cref{tab:supp_length} follows \method-0.8B over streams from 1 to 60 minutes. With the KV memory, it finds 9 of 10 needles after an hour, against 7 with captions only, while the index grows to 7.4\,MB and retrieval stays below 40\,ms.

\begin{table}[!htbp]
\centering
\small
\setlength{\tabcolsep}{4pt}
\begin{tabular}{l cc cc}
\toprule
& \multicolumn{2}{c}{Needle accuracy (\%)} & \multicolumn{2}{c}{iPhone~17~Pro} \\
\cmidrule(lr){2-3} \cmidrule(lr){4-5}
Stream & Ours & Captions only & Index & Retrieval \\
\midrule
1\,min  & \textbf{100} & 90 & 0.1\,MB & 19.0\,ms \\
5\,min  & \textbf{100} & 90 & 0.6\,MB & 39.7\,ms \\
30\,min & \textbf{80}  & 60 & 3.7\,MB & 35.6\,ms \\
60\,min & \textbf{90}  & 70 & 7.4\,MB & 24.9\,ms \\
\bottomrule
\end{tabular}
\caption{\textbf{Accuracy, storage and retrieval time per stream length}, \method-0.8B. Needle accuracy comes from the runs of \cref{fig:memory}a, 10 needles per length, with the KV memory and with captions only. Index size and retrieval time come from the hour run of \cref{tab:phone} and a 1-minute run with the same settings. Retrieval is the index search plus reading the selected blocks back.}
\label{tab:supp_length}
\end{table}

\begin{figure*}[!tp]
\centering
\includegraphics[width=\linewidth]{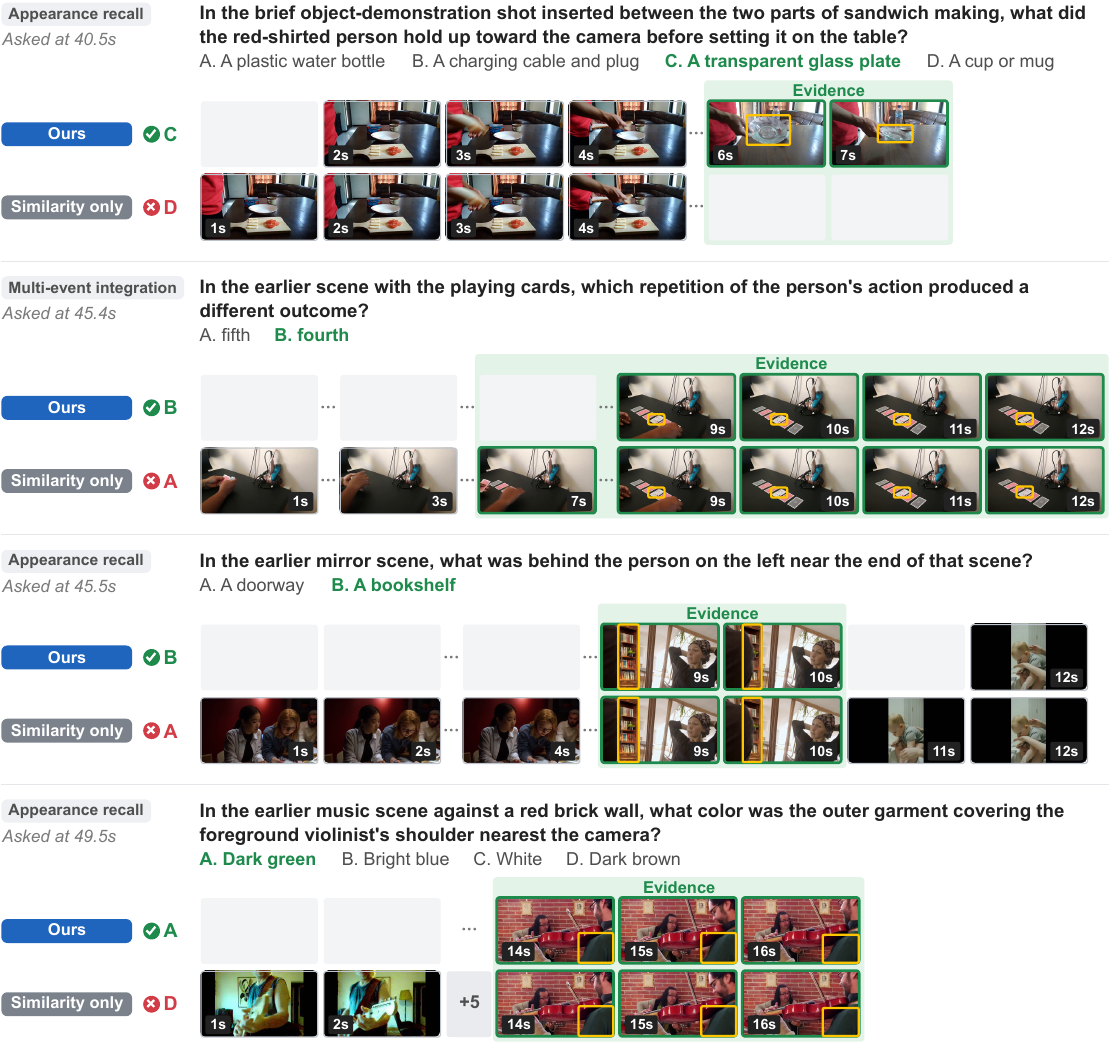}
\caption{\textbf{Scored retrieval recalls the evidence, not the opening of the stream.}
Four TwinPast questions asked 30 to 35\,s after their evidence ends, answered by \method-0.8B with our retrieval score (similarity, sharpness and recency) and with similarity alone.
Each frame is a recalled chunk, and each column is one second of the stream.
Gray boxes mark seconds that a setting does not recall, dots fold the seconds that neither recalls, and +5 stands for five more recalled chunks of the opening scene.
The green band marks the annotated evidence, and amber boxes mark what answers the question.
In the top example, the opening chunks take the place of the evidence.
In the other three, similarity alone also recalls the evidence, along with earlier chunks that pull the answer away from it.}
\label{fig:supp_ret_examples}
\end{figure*}

\noindent\textbf{What retrieval recalls.}
\Cref{fig:supp_ret_examples} shows four TwinPast questions that \method-0.8B answers correctly with its retrieval score and wrongly with similarity alone, the Similarity row of \cref{tab:retrieval}.
Similarity alone recalls one of the first 4\,s of the stream in 81\% of the questions that retrieve, against 46\% with our score, which counters this pull toward the start of the stream.
In these examples, our score recalls 3 to 5 chunks around the evidence, and similarity alone 4 to 10.

\noindent\textbf{The cache and timing correction.}
Until the window first slides, the cached and the rebuilt stream give the same outputs. Afterwards the two drift apart, and timing correction, which trains on the cached stream, is matched to it. On OVO-Timing the cache changes $\pi_0$ by 0.3 and raises ours from 44.8 to 47.6, with fewer answers after the last event (0.34 against 0.47 per question).

\section{Window Length, Frame Rate, and Resolution}
\label{sec:supp_window}

\begin{figure*}[!tp]
\centering
\includegraphics[width=\textwidth]{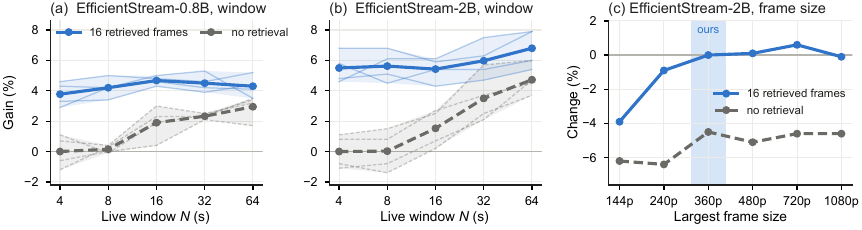}
\vspace{-1.6em}
\caption{\textbf{Window, frame rate and frame size}, StreamBench. (a, b)~Gain over a 4\,s window without retrieval, as the live window $N$ of the phone pipeline grows, without retrieval and with 16 retrieved frames. At one chunk per second, $N$ equals the window $W$ of the main paper. Thin lines are the frame rates of 1, 2, 4 and 8\,fps, and thick lines their mean. (c)~Change from our setting, 640$\times$360 with retrieval, as the largest frame size given to \method-2B varies.}
\label{fig:supp_window}
\end{figure*}

\Cref{fig:supp_window}a and b vary the live window $N$ and the frame rate of the phone pipeline, run on our GPUs, with and without 16 retrieved frames, on all 1,838 StreamBench questions. Each point is the gain over a 4\,s window without retrieval.
Without retrieval, a longer window helps steadily, by 4.7\% from 4 to 64\,s for the 2B model, averaged over frame rates.
With 16 retrieved frames the window matters much less, and 4\,s of live video already scores 0.8\% above 64\,s without retrieval.

\Cref{fig:supp_window}c varies the largest frame size given to \method-2B.
Accuracy saturates at 640$\times$360, which is the size we use on the phone. Larger frames change StreamBench by at most 0.6\%, and retrieval adds 2\% to 6\% at every size.

\section{Timing Failures in Pictures}
\label{sec:supp_timing}

\begin{figure*}[!tp]
    \centering
    \includegraphics[width=\linewidth]{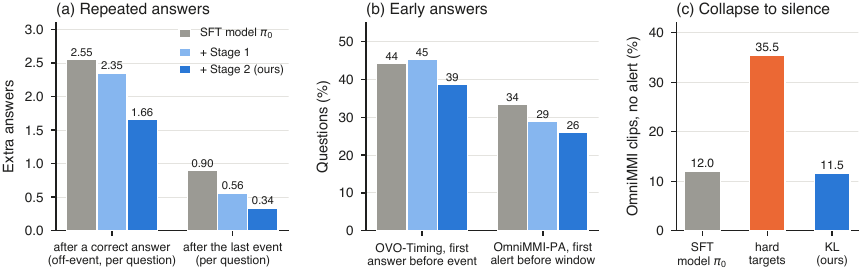}
    \caption{\textbf{Timing failures and their fixes} on \method-4B. (a)~Answers that should not be there. (b)~Answers that come too early. (c)~With hard silence targets in place of the KL term, the corrections teach the model to stay silent.}
    \label{fig:timing}
\end{figure*}

\Cref{fig:timing} shows the behavior behind \cref{tab:timing}. Stage~1 cuts answers after the last event from 0.90 to 0.56 per question, and Stage~2 to 0.34. Stage~2 also cuts repeats after a correct answer from 2.35 to 1.66 per question and first answers before the event from 45.3\% to 38.7\%. With hard silence targets in place of the KL term, 35.5\% of OmniMMI clips get no alert, against 11.5\% with it.

\section{Details of Timing Correction}
\label{sec:supp_correction}
In Stage~1, we subsample the state tokens in the SFT loss~\cite{zeng2026onestreamer}. For each transition between consecutive states, such as \tok{Silence} to \tok{Silence}, we keep at most as many steps as the most frequent transition into \tok{Response}.
Round~1 samples its rollouts, and round~2 decodes them greedily.
Round~1 also trains on 599 reaction records, labeled records from the ViSpeak collections of OneStreamer-1M~\cite{fu2025vispeak} in which the model reacts to a visual cue such as a gesture. On these records, the silence steps within 2 steps of a labeled reaction get neither a target nor the KL term.
In round~2, on records whose event can recur, we drop the corrections to silence after the first labeled answer, because a later response may report a new occurrence.
Those steps get the KL term instead.
The 0.8B and 2B models use Stage~1 and one round of Stage~2, with $\lambda{=}2$.
In their records where an early answer was corrected, the state token of the labeled answer at the event also counts twice in the first term of \cref{eq:correction}.
In our implementation, the first term of \cref{eq:correction} averages over target tokens rather than steps: a wrong response contributes its state token, and a labeled answer contributes all tokens of its turn. The second term averages over the silence steps of each record, and each record is weighted by its number of target tokens.
Both weights counter the silence that the corrections otherwise teach these smaller models.
We chose them on our validation records, and \cref{tab:supp_small_weights} shows their effect on the benchmarks.
With the 4B's weights, one round leaves 23.0\% (2B) and 19.0\% (0.8B) of OmniMMI clips without an alert, against 2.5\% before correction.
With both weights doubled, the 2B alerts again, with 10.0\% of clips without an alert, and improves on every benchmark but LiveProBench, which stays level.
The 0.8B improves on three of the four, and its OmniMMI score stays within 1\%.

\begin{table}[!htbp]
\centering
\small
\resizebox{\linewidth}{!}{%
\begin{tabular}{l cccc}
\toprule
& OVO-Timing & OmniMMI & No alert (\%)\,$\downarrow$ & LiveProBench \\
\midrule
\multicolumn{5}{l}{\textit{\method-2B}} \\
Before correction, $\pi_0$ & 25.7 & 44.0 & \textbf{2.5} & 31.6 \\
Round 1, the 4B's weights & 32.2 & 53.0 & 23.0 & \textbf{50.4} \\
Round 1, both weights doubled (ours) & \textbf{35.4} & \textbf{60.0} & 10.0 & 50.1 \\
\midrule
\multicolumn{5}{l}{\textit{\method-0.8B}} \\
Before correction, $\pi_0$ & 24.5 & 35.0 & \textbf{2.5} & 26.9 \\
Round 1, the 4B's weights & 24.2 & \textbf{51.0} & 19.0 & 43.3 \\
Round 1, both weights doubled (ours) & \textbf{26.4} & 50.0 & 17.0 & \textbf{44.2} \\
\bottomrule
\end{tabular}}
\caption{\textbf{Loss weights on the small models.} One round of correction with the 4B's weights, and with the KL weight and the weight of the labeled answer in corrected records both doubled. All rows use our continuous KV cache. No alert is the share of OmniMMI clips without an alert. The difference between the first and last row of each block is the gain of timing correction reported in \cref{sec:exp_timing}, and the last row of each block is the model in \cref{tab:sota}.}
\label{tab:supp_small_weights}
\end{table}

\begin{figure}[!htbp]
\centering
\includegraphics[width=\linewidth]{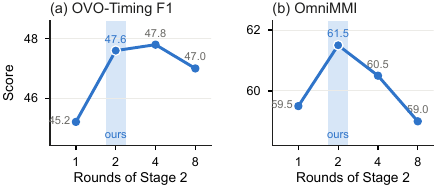}
\vspace{-1.6em}
\caption{\textbf{Number of rounds.} The same records and training steps of Stage~2, split into more rounds.}
\label{fig:supp_rounds}
\end{figure}

\noindent\textbf{Number of rounds.}
We split the same records and training steps of Stage~2 into one, two, four, or eight rounds (\cref{fig:supp_rounds}).
One round scores lower on both benchmarks. More than two rounds change OVO-Timing by less than 1\% and lower OmniMMI, so we use two.

\begin{figure*}[!tp]
\centering
\includegraphics[width=0.85\textwidth]{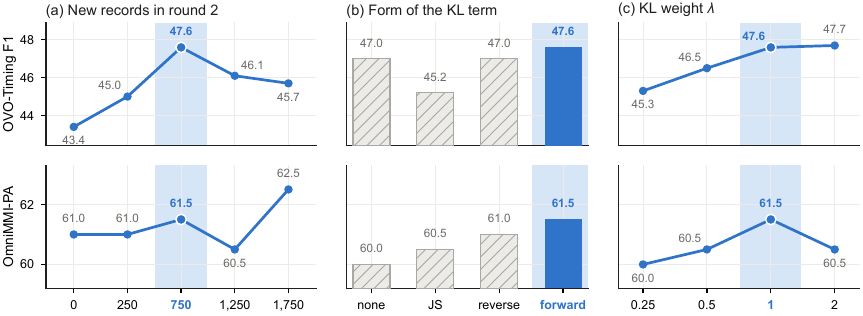}
\vspace{-0.4em}
\caption{\textbf{Settings of the second round} on \method-4B. Each panel changes one setting from ours (blue) and keeps the others.}
\label{fig:supp_stage2}
\end{figure*}

\noindent\textbf{Settings of the second round.}
\Cref{fig:supp_stage2} changes one setting of the second round at a time.
New records drive the gain. Before the second round the model scores 43.4 on OVO-Timing, and 750 new records raise it to 47.6.
More records make the model answer more often. With 1,750, it answers 5.1 times per question instead of 4.2 and 43.0\% of its first answers come before the event against 38.7\%, so OVO-Timing falls to 45.7 while OmniMMI barely moves.
The KL term keeps the alerts. Dropping it in the second round alone leaves 17.0\% of OmniMMI clips without an alert, against 11.5\%, and hard silence targets in its place leave 35.5\% (\cref{tab:timing}).
A weaker term lets early answers back in, with 42.4\% of first answers before the event and an OVO-Timing of 45.3 at $\lambda{=}0.25$. Too strong a term also quiets the model, and at $\lambda{=}2$, 17.0\% of clips again get no alert.
Of the three forms of the term, the forward KL of \cref{eq:correction} scores highest on both benchmarks.

\noindent\textbf{A third round.}
We also ran third rounds from the model after two rounds, each on 250 to 294 mostly new records with 8 to 10 training steps.
Every variant scored below the model after two rounds.
With 1.31 corrections per training record, against 0.30 in the second round, the model became too quiet, with 2.75 answers per OVO-Timing question.
With 0.25 corrections per record, it answered too often again, with 5.79 answers per question and 51.2\% of its first answers before the event.

\noindent\textbf{Training.}
Every stage and round uses batches of 32 records. Stage~1 trains for 94 steps on the 3,000 records. Round~1 trains for 113 steps on the 3,000 corrected rollouts and the 599 reaction records, with 3 warm-up steps and a cosine learning rate from $10^{-4}$ to $10^{-5}$. Round~2 adds the corrected rollouts of $\pi_2$ on the 750 new records to the buffer and trains a new LoRA adapter on the merged weights of $\pi_2$ for 24 steps on batches sampled from the buffer, and its learning rate follows the first 24 steps of a 72-step cosine schedule.

\section{GRPO with a Timing Reward}
\label{sec:supp_rl}

\noindent\textbf{Reward.}
The reward follows how the benchmarks score timing.
An answer within 2 seconds of a labeled answer matches it, one to one, as in OVO-Timing.
We split each rollout into segments. The segment of event $j$ runs from 2 seconds after the previous labeled answer to 2 seconds after its labeled answer, and the tail covers the rest of the stream.
Segment $j$ earns $2h/(h+e+1)$, where $h$ is 1 if event $j$ is matched and $e$ counts the unmatched answers in the segment. A matched event earns 1, a matched event with one extra answer $2/3$, and a missed event 0.
The tail earns 1 if the model stays quiet and 0 otherwise.
A first answer that matches the first event adds 0.5, since OmniMMI scores the first alert.
The record earns the same score over all its answers and events.
Each decision gets 0.7 times the reward of its segment plus 0.3 times the reward of the record, both normalized over the four rollouts of the record.

\noindent\textbf{Training.}
GRPO starts from the SFT model $\pi_0$ and trains LoRA adapters (rank 64, learning rate $10^{-5}$) on the state tokens of the rollouts, which are sampled from the full distribution at temperature 1.
Each step takes 32 records with four rollouts each, and we train for 94 steps, one epoch over the 3,000 records of Stage~1. This makes 12.0K rollouts, three times the 3.8K that timing correction uses, at twice its GPU-hours.
A KL term of weight 0.04 keeps the policy near $\pi_0$, and the labeled answer texts are trained with cross-entropy at weight 0.1, since the reward does not judge content.

\begin{figure*}[!tp]
\centering
\includegraphics[width=\textwidth]{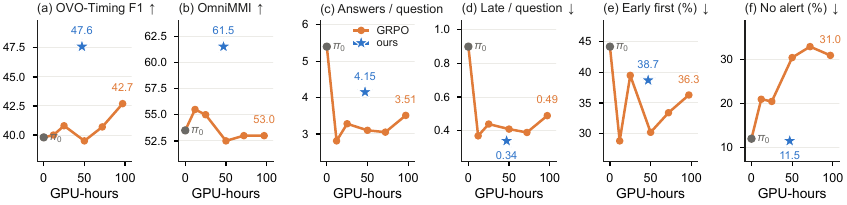}
\vspace{-1.6em}
\caption{\textbf{GRPO from the SFT model $\pi_0$, step by step, against our final model.} GPU-hours count training and rollouts from $\pi_0$. (a)~OVO-Timing F1. (b)~OmniMMI-PA. (c, d)~Answers per OVO-Timing question, in total and after its last event. (e)~Share of first answers before the event. (f)~Share of OmniMMI clips without an alert. Ours is our final model, after Stage~1 and two rounds of correction.}
\label{fig:supp_grpo}
\end{figure*}

\noindent\textbf{Does the reward measure timing?}
On the OVO-Timing outputs of seven models from our experiments, the mean reward has a rank correlation of 0.93 with the F1, and the only swaps are between models within 0.2\% F1.
A policy that raises the reward should therefore raise the benchmark score.
\Cref{fig:supp_grpo} follows the run over its 94 steps. At the end, GRPO reaches 42.7 on OVO-Timing and 53.0 on OmniMMI-PA, against 47.6 and 61.5 for our final model (\cref{tab:timing}).

\section{On-Device Deployment}
\label{sec:supp_phone}
OneStreamer releases no model smaller than 4B, so the OneStreamer row of \cref{tab:phone} runs our 0.8B weights with OneStreamer's protocol, which rebuilds the prompt with the whole caption memory after every question. The other baselines of \cref{tab:phone} are the small models their authors release.

\noindent\textbf{Protocol of the hour runs.}
Every run uses one iPhone~17~Pro with iOS~26.6 and MLX-Swift~0.32.3, and every model runs fully on the device in the precision it is released in. The video is one hour at 640$\times$360, made of six long videos joined, and 12 open-ended questions arrive every 5 minutes. The stream is paced live: second $s$ is processed no earlier than $s$ seconds after the start, and no frame is dropped, so a method that is slower than real time falls behind and its answer time includes that lag. The phone runs on battery with the screen on at automatic brightness, Auto-Lock off and the app in front. Power and battery use come from the battery log of iOS, sampled every 20\,s, and the peak temperature is that of the battery. Room temperature is not controlled. The runs are indoors, and each starts with the battery at 24 to 30\,$^\circ$C. TwinPast on the phone uses 100 of its questions, in 50 twin pairs, and OmniMMI-PA all 200 clips. \Cref{tab:supp_phone} adds baselines to \cref{tab:phone}, each with its own memory and answering rule, and applies DeltaS to Qwen3.5-0.8B~\cite{qwen2026qwen35}.

\begin{figure}[!htbp]
\centering
\includegraphics[width=\linewidth]{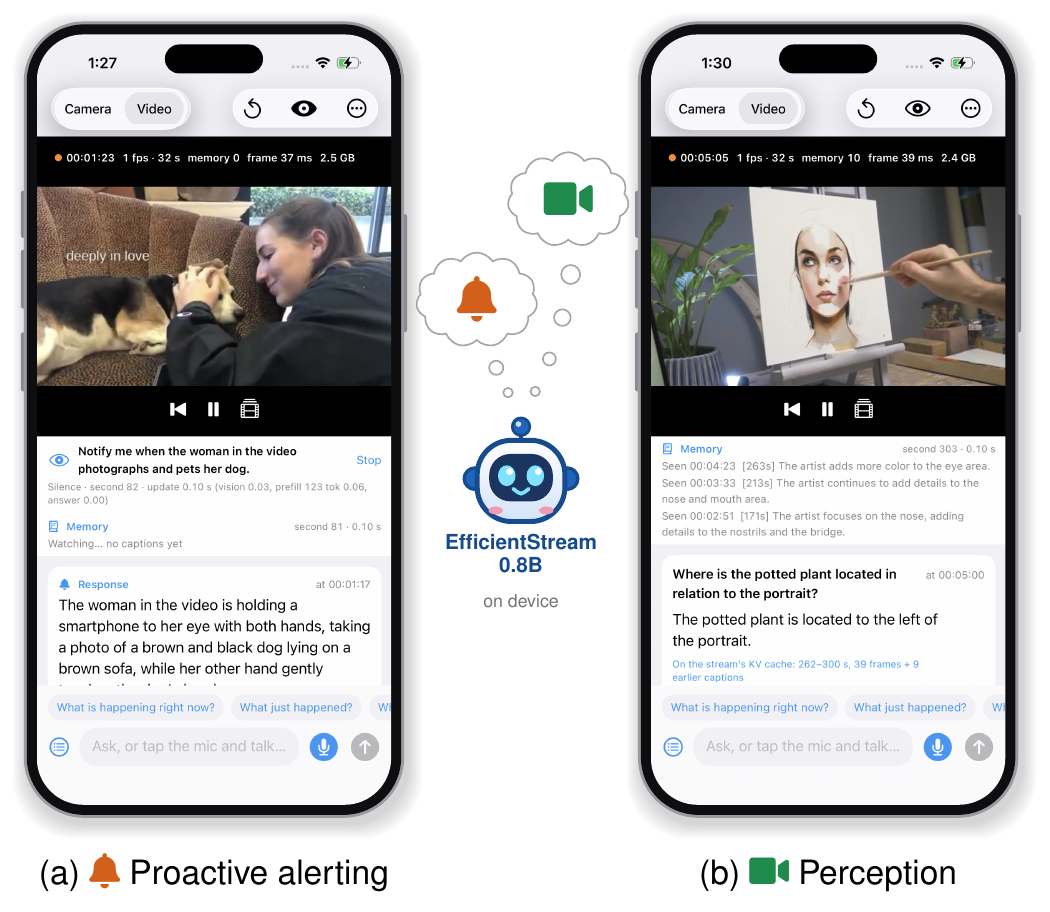}
\caption{\textbf{\method-0.8B on an iPhone~17~Pro.} (a)~The model is asked to report when the woman photographs and pets her dog. (b)~The model answers a question about the scene from its KV cache.}
\label{fig:supp_phone_demo}
\end{figure}

\begin{table}[!htbp]
\centering
\def\tth#1{\begin{tabular}[b]{@{}c@{}}#1\end{tabular}}
\resizebox{\linewidth}{!}{%
\begin{tabular}{l cccccc}
\toprule
& \tth{TwinPast\\$\uparrow$} & \tth{OmniMMI-\\PA\,$\uparrow$} & \tth{Answer\\(s)\,$\downarrow$} & \tth{Power\\(W)\,$\downarrow$} & \tth{Battery\\(\%/h)\,$\downarrow$} & \tth{Peak\\($^\circ$C)\,$\downarrow$} \\
\midrule
Streamo-3B~\cite{xia2025streamo} & 23.7 & 30.0 & 315 & 4.51 & 27.0 & 48.3 \\
MMDuet2-3B~\cite{wang2025mmduet2} & 49.1 & \textbf{49.5} & 137 & 4.02 & 23.0 & 48.1 \\
HERMES-4B~\cite{zhang2026hermes} & \textbf{52.0} & 44.0 & 276 & 4.57 & 25.2 & 47.9 \\
SAVEMem-3B~[\hyperlink{suppref.69}{69}] & 51.0 & 40.0 & 92.7 & 2.78 & 15.8 & 40.2 \\
SimpleStream-3B~\cite{shen2026simplestream} & 48.0 & 38.0 & 572 & 4.57 & 25.4 & 47.3 \\
InfiniteVL-4B~\cite{tao2025infinitevl} & 47.0 & 2.0 & 84.9 & 4.78 & 26.3 & 47.3 \\
ReKV-0.5B~\cite{di2025rekv} & 48.0 & 45.5 & 1.62 & 4.87 & 27.7 & 47.3 \\
DeltaS-0.8B~\cite{kwon2026deltas} & 46.0 & 19.0 & 3.48 & 4.48 & 24.6 & 47.2 \\
MEMO~\cite{li2026memo} & 48.7 & 42.0 & 5.24 & 4.50 & 24.9 & 47.8 \\
Ours, OneStreamer~\cite{zeng2026onestreamer} & 41.0 & 33.0 & 6.54 & 2.56 & 13.8 & 40.0 \\
\rowcolor[HTML]{E6EEF8} \textbf{Ours} & 51.0 & \textbf{49.5} & \textbf{0.33} & \textbf{1.48} & \textbf{7.9} & \textbf{32.9} \\
\bottomrule
\end{tabular}}
\caption{\textbf{One hour of live video on an iPhone~17~Pro, more baselines.} The rows of \cref{tab:phone} with six more methods. }
\label{tab:supp_phone}
\end{table}
On OmniMMI-PA, \method-0.8B keeps 49.5 on the phone against 50.0 on the GPU (\cref{tab:sota}), and the same weights with OneStreamer's protocol reach 33.0. \Cref{fig:supp_phone_demo} shows the app on the phone, alerting on a proactive request and answering a question of the hour run.

\section{More Implementation Details}
\label{sec:supp_impl}

\noindent\textbf{Benchmark protocols.}
StreamBench is judged by Llama-3-8B. ProactiveVideoQA reports PAUC at $\omega{=}0.5$, averaged over its four domains, and is judged by Qwen3-235B, the same judge as OneStreamer~\cite{zeng2026onestreamer}. OVO-Timing uses sampled decoding averaged over 2 seeds, and the other timing benchmarks use greedy decoding.

\Cref{tab:supp_impl} lists the training and inference settings of \method-0.8B and -2B, which share one recipe.

\begin{table}[!htbp]
\centering
\small
\setlength{\tabcolsep}{4pt}
\begin{tabular}{@{}ll@{}}
\toprule
\multicolumn{2}{@{}l}{\textit{Training}} \\
Base model & Qwen3.5-0.8B, Qwen3.5-2B~\cite{qwen2026qwen35} \\
Data & 969,843 OneStreamer-1M records~\cite{zeng2026onestreamer} \\
 & 70,000 LLaVA-Video-178K records~\cite{zhang2025llavavideo} \\
Frames & $f{=}4$, as 2 blocks of 2 frames \\
Window & up to 32 chunks (128 frames) \\
Frame size & 3,136 to 100,352 pixels \\
Sequence length & up to 24,000 tokens \\
New tokens & 5 state tokens \\
Loss & responses and changes of state, \\
 & 15\% of the other state tokens \\
Trained parts & language model, vision projector \\
Optimizer & AdamW, $\beta{=}(0.9, 0.999)$, weight decay 0 \\
Learning rate & $10^{-5}$, 3\% warmup, cosine decay to 0 \\
Global batch & 192 windows \\
Steps & 5,415 (one epoch) \\
Precision & bf16, FSDP, FlashAttention-2 \\
Hardware & 12 to 32 AMD MI210 GPUs \\
\midrule
\multicolumn{2}{@{}l}{\textit{Inference}} \\
Frames & $f{=}1$, first frame of each second \\
Window & $W{=}32$ chunks \\
Frame size & at most 230,400 pixels \\
Newest chunk & source resolution (GPU only) \\
Caption length & up to 128 tokens, greedy \\
Answer length & 96 (multiple choice), 128 (open-ended), \\
 & 16 (OVO-Bench forward) tokens, greedy \\
\bottomrule
\end{tabular}
\caption{\textbf{Implementation details} of \method-0.8B and -2B.}
\label{tab:supp_impl}
\end{table}

\Cref{tab:supp_stages} lists every training stage, from the SFT model to the two rounds of timing correction, next to the GRPO baseline.

\begin{table*}[!tp]
\centering
\small
\setlength{\tabcolsep}{5pt}
\resizebox{\linewidth}{!}{
\begin{tabular}{@{}l ccccc@{}}
\toprule
& \textit{SFT model $\pi_0$} & \textit{Stage~1} & \textit{Stage~2, round~1} & \textit{Stage~2, round~2} & \textit{GRPO (baseline)} \\
\midrule
Starts from & Qwen3.5 (0.8B, 2B), Qwen3-VL (4B) & $\pi_0$ & $\pi_1$ & merged $\pi_2$ & $\pi_0$ \\
Records & 969,843 + 70,000 & 3,000 & 3,000 rollouts + 599 & buffer + 750 new records & 3,000 \\
Rollouts & -- & -- & sampled & greedy & 4 per record, $T{=}1$ \\
\midrule
Trained parts & LM + vision projector & LoRA, rank 64 & LoRA, rank 64 & new LoRA, rank 64 & LoRA, rank 64 \\
Learning rate & $10^{-5}$, cosine to 0 & $10^{-4}$ & $10^{-4}$ to $10^{-5}$, cosine & first 24 of 72 cosine steps & $10^{-5}$ \\
Batch & 192 windows & 32 records & 32 records & 32 records & 32 records \\
Steps & 5,415 & 94 & 113 & 24 & 94 \\
Regularizer & -- & -- & KL toward $\pi_k$ & KL toward $\pi_k$ & KL 0.04 toward $\pi_0$ \\
\bottomrule
\end{tabular}
}
\caption{\textbf{Training stages of \method.} Stage~1 and the two rounds of Stage~2 form timing correction (\cref{sec:timing}). GRPO is the baseline of \cref{sec:exp_timing} and uses twice the GPU-hours of timing correction. The SFT records come from OneStreamer-1M~\cite{zeng2026onestreamer} and LLaVA-Video-178K~\cite{zhang2025llavavideo}. The settings of the SFT column are those of the 0.8B and 2B models (\cref{tab:supp_impl}).}
\label{tab:supp_stages}
\end{table*}

\begin{table*}[!tp]
\centering
\small
\setlength{\tabcolsep}{3.65pt}
\begin{tabular}{l cccc ccccccc cccc c}
\toprule
\multicolumn{17}{l}{(a) OVO-Bench (\%)} \\
\midrule
& \multicolumn{4}{c}{Backward} & \multicolumn{7}{c}{Real-time} & \multicolumn{4}{c}{Forward} & \\
\cmidrule(lr){2-5} \cmidrule(lr){6-12} \cmidrule(lr){13-16}
Model & ASI & EPM & HLD & \textit{Mean} & ACR & ATR & FPD & OCR & OJR & STU & \textit{Mean} & CRR & REC & SSR & \textit{Mean} & Overall \\
\midrule
GPT-5.4 & 72.3 & 52.9 & 26.9 & 50.7 & 67.9 & 75.9 & 62.4 & 72.5 & 54.4 & 59.6 & 65.4 & 46.7 & 43.8 & 65.2 & 51.9 & 56.0 \\
Gemini-3.1-Pro & 81.1 & 65.7 & 60.8 & 69.2 & 72.5 & 81.9 & 78.2 & 85.9 & 72.8 & 68.5 & 76.6 & 65.0 & 54.4 & 70.4 & 63.3 & 69.7 \\
\midrule
M4 & 48.7 & 40.4 & 23.1 & 37.4 & 48.6 & 59.5 & 53.5 & 50.3 & 56.0 & 39.9 & 51.3 & 52.1 & 9.0 & 57.7 & 39.6 & 42.8 \\
MMDuet2 & 50.7 & 45.5 & 20.4 & 38.9 & 46.8 & 64.7 & 59.4 & 63.1 & 53.8 & 42.1 & 55.0 & 51.7 & 29.5 & 59.1 & 46.8 & 46.9 \\
InfiniteVL & 50.7 & 47.1 & 3.2 & 33.7 & 51.4 & 59.5 & 61.4 & 72.5 & 57.6 & 39.9 & 57.0 & 57.9 & 17.6 & 67.4 & 47.7 & 46.1 \\
Qwen3.5-0.8B & 50.7 & 51.2 & 15.6 & 39.2 & 70.6 & 75.9 & 71.3 & 91.3 & 72.8 & 50.6 & 72.1 & 60.0 & 19.9 & 68.2 & 49.4 & 53.5 \\
Qwen3.5-2B & 54.1 & 60.6 & 16.7 & 43.8 & 72.5 & 77.6 & 76.2 & 92.0 & 76.6 & 55.6 & 75.1 & 45.0 & 24.4 & 65.2 & 44.9 & 54.6 \\
OneStreamer & \textbf{73.0} & 62.3 & \textbf{99.5} & \textbf{78.2} & 78.9 & \textbf{81.9} & \textbf{77.2} & \textbf{93.3} & \textbf{82.1} & \textbf{71.9} & \textbf{80.9} & 57.1 & \textbf{36.1} & 79.5 & 57.6 & 72.2 \\
\midrule
\rowcolor[HTML]{E6EEF8} \method-4B & 68.2 & \textbf{66.3} & \textbf{99.5} & 78.0 & \textbf{84.4} & 81.0 & 75.3 & 92.0 & \textbf{82.1} & 69.7 & 80.7 & \textbf{61.3} & 35.4 & \textbf{80.3} & \textbf{59.0} & \textbf{72.6} \\
\rowcolor[HTML]{E6EEF8} \method-2B & 60.1 & 62.3 & 97.3 & 73.3 & 72.5 & 74.1 & 75.3 & 89.3 & 75.5 & 63.5 & 75.0 & 47.1 & 28.7 & 77.9 & 51.2 & 66.5 \\
\rowcolor[HTML]{E6EEF8} \method-0.8B & 54.1 & 53.9 & \textbf{99.5} & 69.1 & 71.6 & 74.1 & 66.3 & \textbf{93.3} & 75.5 & 63.5 & 74.1 & 40.8 & 26.2 & 74.1 & 47.1 & 63.4 \\
\bottomrule
\end{tabular}\\[8pt]
\begin{tabular}{l w{c}{30.2pt}w{c}{30.2pt}w{c}{30.2pt}w{c}{30.2pt}w{c}{30.2pt}w{c}{30.2pt}w{c}{30.2pt}w{c}{30.2pt}w{c}{30.2pt}w{c}{30.2pt}w{c}{30.2pt}}
\toprule
\multicolumn{12}{l}{(b) StreamingBench real-time (\%)} \\
\midrule
Model & OP & CR & CS & ATP & EU & TR & PR & SU & ACP & CT & Overall \\
\midrule
GPT-5.4 & 81.7 & 85.2 & 83.0 & 85.6 & 77.5 & 86.6 & 82.4 & 72.0 & 69.7 & 62.7 & 78.8 \\
Gemini-3.1-Pro & 88.6 & 94.5 & 91.5 & 86.9 & 81.9 & 94.1 & 84.3 & 76.0 & 76.2 & 75.7 & 85.2 \\
\midrule
JoyAI-VL & 90.0 & 82.8 & 94.3 & 91.9 & 86.0 & 94.7 & 86.1 & 79.3 & 85.2 & 43.6 & 85.4 \\
M4 & 66.5 & 61.7 & 63.7 & 64.3 & 68.8 & 52.7 & 56.5 & 52.4 & 53.0 & 42.0 & 58.4 \\
MMDuet2 & 74.4 & 76.6 & 72.6 & 78.1 & 70.8 & 73.8 & 69.4 & 63.0 & 65.2 & 51.3 & 70.0 \\
InfiniteVL & 72.6 & 62.5 & 65.6 & 74.8 & 72.0 & 68.9 & 62.0 & 58.1 & 61.4 & 34.6 & 64.6 \\
OneStreamer & 91.6 & 78.1 & \textbf{95.9} & \textbf{93.2} & 83.4 & 94.4 & 87.0 & \textbf{80.5} & \textbf{85.5} & 58.0 & 86.8 \\
\midrule
\rowcolor[HTML]{E6EEF8} \method-4B & \textbf{91.9} & \textbf{81.3} & 95.6 & \textbf{93.2} & \textbf{87.3} & \textbf{95.0} & \textbf{88.9} & 79.3 & 84.9 & \textbf{59.0} & \textbf{87.3} \\
\rowcolor[HTML]{E6EEF8} \method-2B & 91.3 & 78.9 & 89.9 & 90.6 & 82.8 & 93.8 & 82.4 & 76.4 & 79.6 & 56.4 & 84.1 \\
\rowcolor[HTML]{E6EEF8} \method-0.8B & 88.6 & 59.4 & 87.4 & 90.9 & 80.3 & 91.3 & 74.1 & 71.5 & 76.4 & 45.7 & 79.8 \\
\bottomrule
\end{tabular}
\caption{\textbf{Per-task results on perception and memory}, from the runs and scorers of \cref{tab:sota}. Each overall score matches its cell there, and other models are listed where that cell comes from our own run. \textbf{Bold} marks the best model with at most 4B parameters, as in \cref{tab:sota}. (a)~Backward has action sequence identification (ASI), episodic memory (EPM) and hallucination detection (HLD). Real-time has action (ACR), attribute (ATR) and object (OJR) recognition, future prediction (FPD), text recognition (OCR) and spatial understanding (STU). Forward has clues reveal responding (CRR), repetition event count (REC) and sequential steps recognition (SSR). Each part is the mean of its subtasks, and Overall is the mean of the three parts. (b)~Object perception (OP), causal reasoning (CR), clips summarization (CS), attribute perception (ATP), event understanding (EU), text-rich understanding (TR), prospective reasoning (PR), spatial understanding (SU), action perception (ACP) and counting (CT). GPT-5.4, Gemini-3.1-Pro, M4 and MMDuet2 are scored on the 2,500 questions of the StreamingBench release, and the other models on 2,495 of them.}
\label{tab:supp_tasks}
\end{table*}

\section{Prompts}
\label{sec:supp_prompt}
\begin{figure*}[!tp]
\centering
\includegraphics[width=\textwidth]{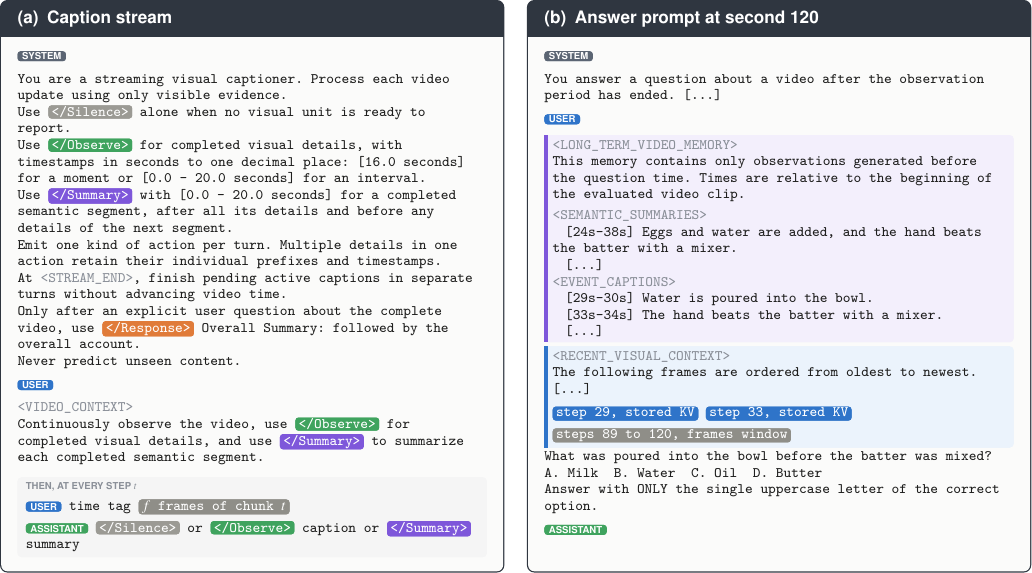}
\vspace{-1.2em}
\caption{\textbf{Prompts of \method.} (a)~The caption stream. \method-0.8B is trained with this system prompt and first user turn. At every later step, the user turn holds a time tag and the frames of the chunk, and the model replies with a state token and, for a caption or a summary, its text. (b)~The answer prompt of a question at second 120. Blue blocks are the stored KV of the retrieved steps, placed without prefill, and the gray block is the frames window, prefilled from the vision features computed during streaming. Role labels stand for the chat markers of the model, and [\dots] marks shortened text.}
\label{fig:supp_prompt}
\end{figure*}

\begin{figure*}[!tp]
\centering
\includegraphics[width=\textwidth]{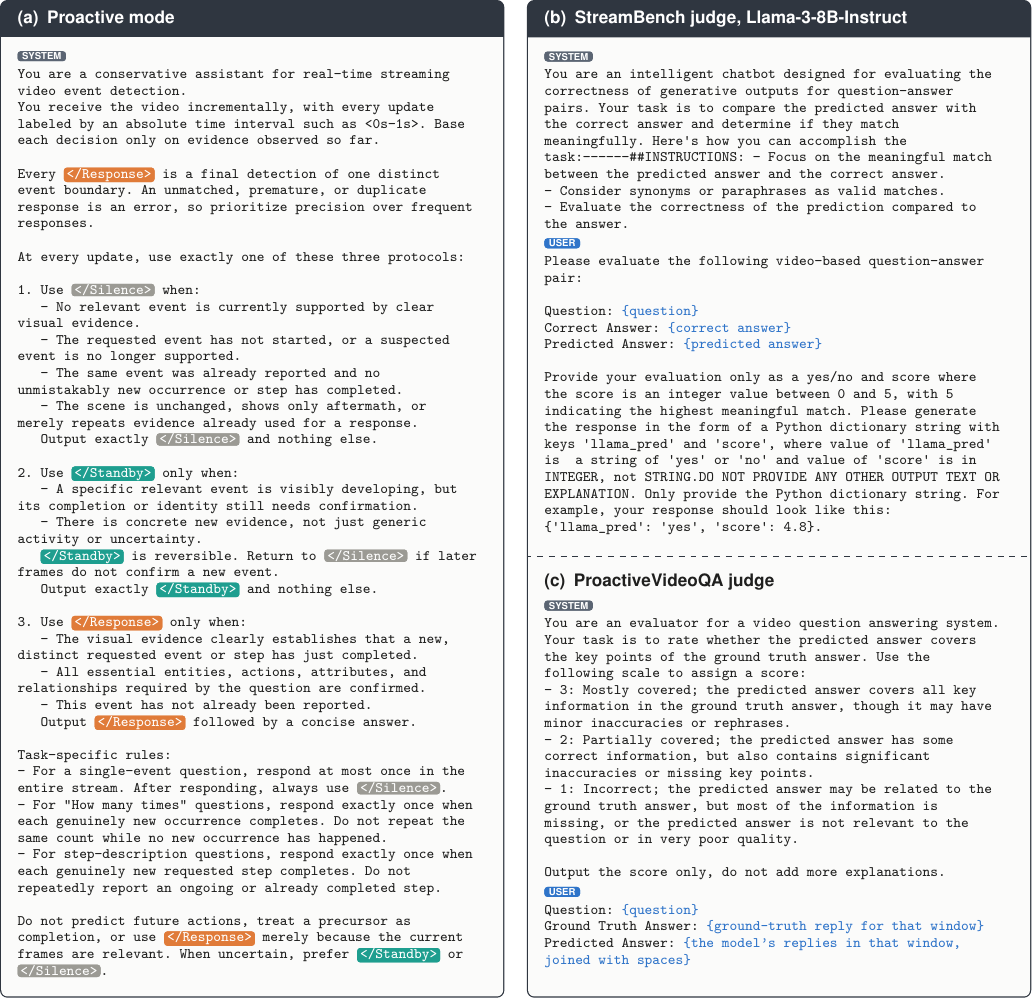}
\vspace{-1.2em}
\caption{\textbf{Prompts of the proactive mode and of the judges.} (a)~The system prompt of \method in proactive mode, used on OVO-Timing, OmniMMI, ProactiveVideoQA and LiveProBench. (b)~The StreamBench judge replies with yes or no and a score from 0 to 5. The accuracy of a class is the share of yes, and StreamBench is the mean over its six classes. (c)~The ProactiveVideoQA judge scores each reply that the model gives inside a ground-truth reply window from 1 to 3, and the scores feed PAUC at $\omega{=}0.5$. Fields in blue braces are filled in for each question.}
\label{fig:supp_prompt_more}
\end{figure*}

\Cref{fig:supp_prompt}a gives the system prompt and the first user turn of the caption stream word for word, and the turns of every later step. \Cref{fig:supp_prompt}b shows the answer prompt of a question asked at second 120 of the cake video of \cref{fig:captions}, with a window of $W{=}32$ steps. Steps 1 to 88 have left the window, and retrieval selects steps 29 and 33. We prefill the text and the frames window. The KV blocks of the two retrieved steps are read from storage and placed without prefill, with their keys rotated to the positions right after the caption memory. \Cref{fig:supp_prompt_more} gives the system prompt of the proactive mode and the prompts of the StreamBench and ProactiveVideoQA judges, also word for word.

\section{Results per Task}
\label{sec:supp_tasks}
\Cref{tab:supp_tasks,tab:supp_tasks_lpb} break the scores of \cref{tab:sota} down by task. \textbf{Streaming training mostly teaches the past.} \method-0.8B gains 9.9\% over its base model Qwen3.5-0.8B on OVO-Bench, almost all on backward tracing, where hallucination detection rises from 15.6\% to 99.5\%. \textbf{Scale buys reasoning more than perception.} From 0.8B to 4B, object perception on StreamingBench changes by 3.3\%, while causal reasoning gains 21.9\% and dedup counting on LiveProBench 31.4\%. \textbf{Timing correction pays off where the reply has to wait.} \method-4B leads OneStreamer-4B on forward responding in OVO-Bench (59.0\% against 57.6\%) and on long report in LiveProBench (50.0\% against 38.0\%).

\begin{table}[!htbp]
\centering
\footnotesize
\setlength{\tabcolsep}{4.15pt}
\begin{tabular}{l cccccc c}
\toprule
Model & AA & DC & FE & IR & LR & WR & Mean \\
\midrule
GPT-5.4$^\bigstar$ & 24.8 & 32.8 & 65.3 & 40.8 & 25.0 & 33.8 & 37.1 \\
Gemini-3.1-Pro$^\bigstar$ & 30.3 & 1.5 & 70.8 & 46.3 & 35.9 & 51.3 & 39.3 \\
\midrule
OASIS$^\bigstar$ & 41.2 & 13.4 & 60.8 & 51.4 & 37.0 & 65.0 & 44.8 \\
VideoLLM-online & 0.0 & 0.0 & 6.8 & 0.0 & 0.0 & 0.0 & 1.1 \\
Flash-VStream$^\bigstar$ & 0.0 & 13.4 & 49.8 & 28.9 & 12.0 & 35.0 & 23.2 \\
TimeChat-Online$^\bigstar$ & 0.0 & 0.0 & 30.9 & 16.1 & 21.7 & 12.5 & 13.5 \\
StreamForest$^\bigstar$ & 18.1 & 9.0 & 57.3 & 36.7 & 18.5 & 41.3 & 30.1 \\
ReKV$^\bigstar$ & 2.5 & 10.5 & 45.5 & 36.2 & 32.6 & 48.8 & 29.4 \\
Em-Garde & 17.7 & 0.0 & 31.3 & 33.9 & 5.4 & 21.3 & 18.3 \\
\midrule
Mage-VL & 47.9 & 1.5 & 30.4 & 29.4 & 0.0 & 2.5 & 18.6 \\
MMDuet2 & 33.2 & 3.0 & 47.5 & 40.8 & 20.7 & 45.0 & 31.7 \\
Streamo & 18.1 & 0.0 & 17.9 & 15.6 & 25.0 & 18.8 & 15.9 \\
InfiniteVL$^\bigstar$ & 0.0 & 0.0 & 33.3 & 1.4 & 1.1 & 0.0 & 6.0 \\
StreamTTT$^\bigstar$ & 0.8 & 3.0 & 62.5 & 53.2 & 16.3 & 46.3 & 30.4 \\
Qwen3-VL & 55.5 & 28.4 & 69.5 & 53.7 & 21.7 & 26.3 & 42.5 \\
OneStreamer & \textbf{80.3} & \textbf{52.2} & \textbf{73.0} & 59.6 & 38.0 & 50.0 & 58.9 \\
\midrule
\rowcolor[HTML]{E6EEF8} \method-4B & 71.0 & 49.3 & 69.5 & \textbf{64.2} & \textbf{50.0} & \textbf{66.3} & \textbf{61.7} \\
\rowcolor[HTML]{E6EEF8} \method-2B & 58.8 & 26.9 & 61.3 & 55.1 & 42.4 & 56.3 & 50.1 \\
\rowcolor[HTML]{E6EEF8} \method-0.8B & 45.8 & 17.9 & 54.9 & 47.3 & 45.7 & 53.8 & 44.2 \\
\bottomrule
\end{tabular}
\caption{\textbf{LiveProBench per subset} (\%), from the runs and scorer of \cref{tab:sota}. The subsets are anomaly alert (AA), dedup counting (DC), first evidence (FE), immediate response (IR), long report (LR) and window response (WR). FE is the geometric mean of the rate of speaking at the first evidence and the rate of staying silent before it. The score of \cref{tab:sota} is the mean of the six, as in the official harness. \textbf{Bold} as in \cref{tab:supp_tasks}. $^\bigstar$By per-second polling (\cref{sec:supp_polling}).}
\label{tab:supp_tasks_lpb}
\end{table}

\section{Baselines by Per-Second Polling}
\label{sec:supp_polling}
We evaluate the proactive cells of the models marked $^\bigstar$ in \cref{tab:sota} by per-second polling, StreamingBench's protocol for offline models. Three of them, Flash-VStream, TimeChat-Online and StreamForest, have no released mechanism for deciding when to respond, and run as streaming models in OneStreamer's session, they did not respond on the items we tested. In this protocol, every second the model sees the stream so far and is asked, with the question, whether it is the right time to respond, and a yes is its reply time. On OmniMMI the poll asks whether to alert, on OVO-Timing whether to answer, with OVO-Bench's yes/no questions for counting and steps, and on LiveProBench whether to respond, after which the model is asked for the reply.
Flash-VStream is polled through its offline call on at most 120 uniform 1\,fps frames of the stream so far, TimeChat-Online with its official frames and StreamForest with its memory. On OVO-Timing, Flash-VStream says yes at 89\% of the counting polls and TimeChat-Online at 29\%, and on OmniMMI the first alert of Flash-VStream comes before the event in 79\% of the clips.
Decoding is greedy, and ProactiveVideoQA is judged by Qwen3-235B as the mean of its four domains.
Polling favors the polled model, since it does not have to keep the question in mind or decide by itself when to respond, as the other models of \cref{tab:sota} do from a single question.

\section{Closed-Source Models}
\label{sec:supp_closed}
Neither GPT-5.4~\cite{openai2026gpt54} (\texttt{gpt-5.4-2026-03-05}, on Azure) nor Gemini-3.1-Pro~\cite{google2026gemini31} (\texttt{gemini-3.1-pro-preview}, on Vertex AI) reports these benchmarks, so we evaluate both ourselves. We keep their inputs as close to those of the open models as the APIs allow: the same frames, each benchmark's own protocol and scorer, and only what an API refuses counted against them.

\noindent\textbf{Perception and memory.}
Each benchmark runs with its protocol for offline and proprietary models. The model sees only the frames up to the question time and is scored by the benchmark's own scorer, and StreamBench is judged by Llama-3-8B, as for every other row. Both models receive the same frames, at most 50 per question sampled uniformly, since the Azure API accepts at most 50 images per request. GPT-5.4 receives them as images at low detail, the setting of OVO-Bench's own GPT evaluation. Gemini-3.1-Pro receives the same frames as one clip at 1\,fps at its lowest media resolution, its native video input, so both spend a similar number of tokens per frame (about 80 and 65). Both reason at the lowest effort their APIs allow: GPT-5.4 used no reasoning tokens at its default, and Gemini-3.1-Pro runs at its low thinking level.

\noindent\textbf{Latency.}
We send one request at a time and time it from sending the question with its frames to receiving the full answer, on 50 questions each from OVO-Bench, StreamingBench and StreamBench, without the time to prepare the frames. These are wall-clock times of a cloud service, not of one AMD MI210 as for the other models.

\begin{figure*}[!tp]
\centering
\includegraphics[width=\textwidth]{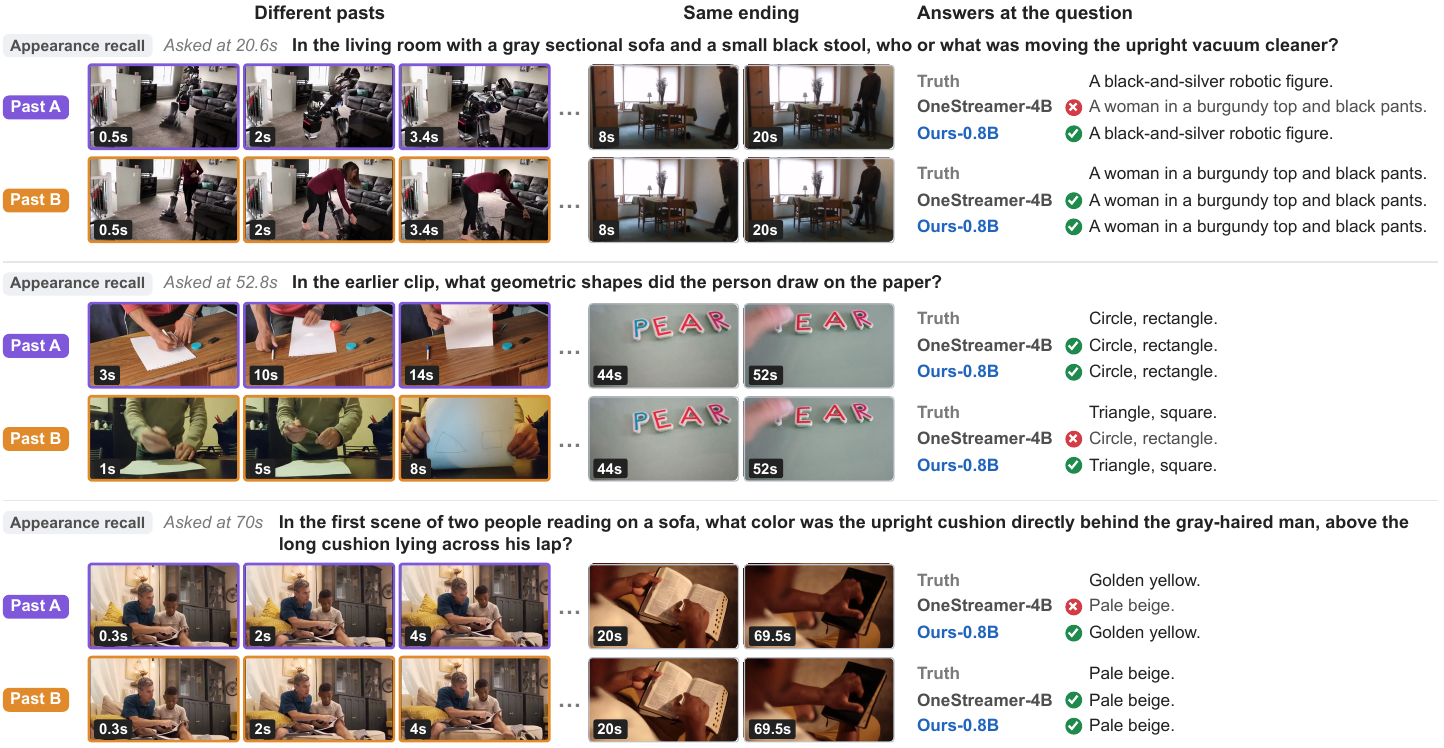}
\caption{\textbf{Qualitative examples on TwinPast.} The two videos of each pair differ only in an earlier scene (colored frames), end the same way (gray frames), and receive the same question at the same time. OneStreamer-4B gives both videos the same answer, while \method-0.8B answers both correctly.}
\label{fig:qual_twinpast}
\end{figure*}
\begin{figure*}[!tp]
\centering
\includegraphics[width=\textwidth]{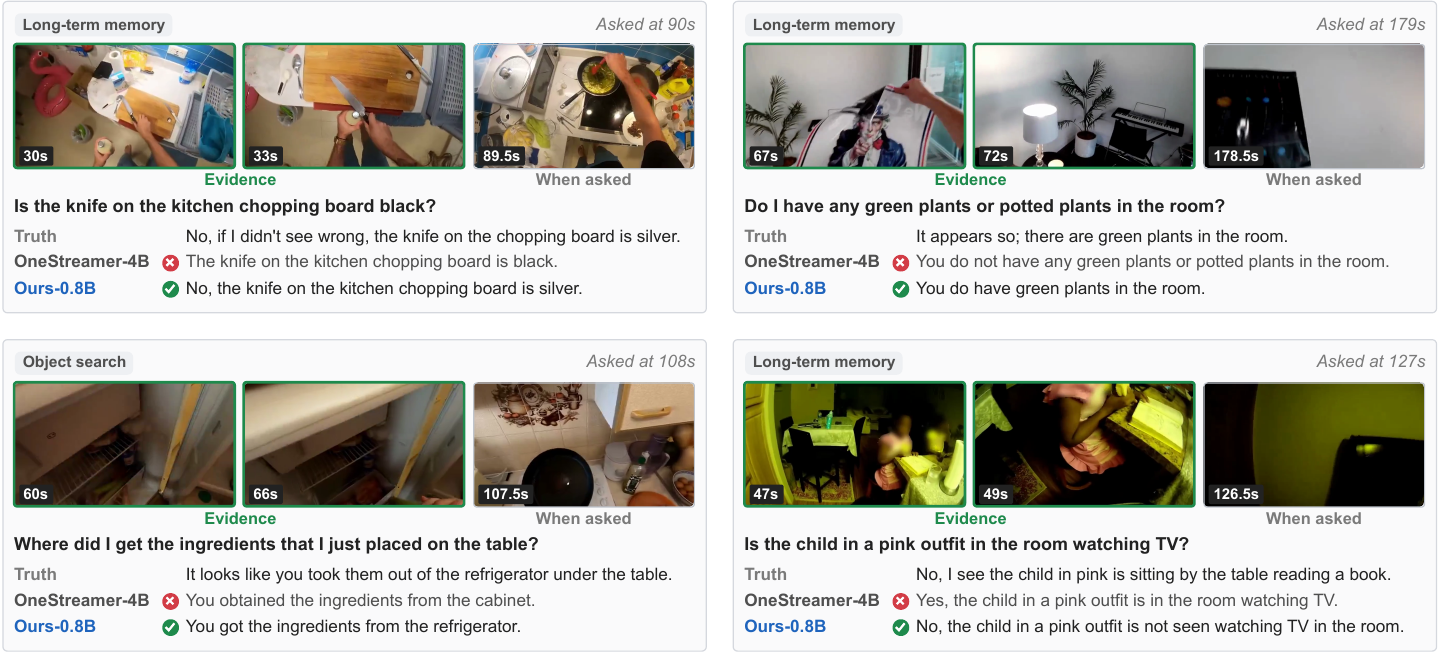}
\caption{\textbf{Qualitative examples on StreamBench.} The evidence for each question (green frames) left the recent frames at least 40 seconds before the question. The benchmark judge marks every answer of OneStreamer-4B as wrong and every answer of \method-0.8B as right.}
\label{fig:qual_streambench}
\end{figure*}

\section{When Proactive Models Alert}
\label{sec:supp_alerts}
OmniMMI-PA asks a model to alert once, when an awaited event happens.
\Cref{tab:supp_alerts} compares each model's first alert with the annotated time of the event, in the runs behind the OmniMMI-PA column of \cref{tab:sota}.
Most models alert before the event, InfiniteVL in 97.5\% of the clips, Mage-VL in 94.0\% and Em-Garde in 89.0\%.
Many also keep alerting.
Mage-VL, Em-Garde and MMDuet2 alert 7 to 15 times per clip for a single event, and \method-4B 1.2 times.
Only TimeChat-Online alerts early less often than \method, and it gives no alert in 36.0\% of the clips.

\begin{table}[!htbp]
\centering
\small
\setlength{\tabcolsep}{4pt}
\begin{tabular}{@{}lcccc@{}}
\toprule
Model & On time & Early & Late & No alert \\
\midrule
InfiniteVL$^\bigstar$ & 2.0 & 97.5 & 0.5 & 0.0 \\
Mage-VL & 5.5 & 94.0 & 0.5 & 0.0 \\
Em-Garde & 9.5 & 89.0 & 1.0 & 0.5 \\
Flash-VStream$^\bigstar$ & 16.5 & 79.0 & 1.5 & 3.0 \\
StreamTTT$^\bigstar$ & 21.5 & 78.5 & 0.0 & 0.0 \\
M4 & 16.5 & 70.0 & 13.5 & 0.0 \\
GPT-5.4$^\bigstar$ & 28.5 & 67.5 & 1.5 & 2.5 \\
Streamo & 30.0 & 55.0 & 10.5 & 4.5 \\
StreamForest$^\bigstar$ & 47.0 & 49.5 & 2.0 & 1.5 \\
Gemini-3.1-Pro$^\bigstar$ & 48.5 & 49.0 & 1.5 & 1.0 \\
MMDuet2 & 49.5 & 44.0 & 1.0 & 5.5 \\
OASIS$^\bigstar$ & 53.0 & 35.0 & 4.5 & 7.5 \\
ReKV$^\bigstar$ & 46.0 & 34.0 & 3.0 & 17.0 \\
OneStreamer & 49.5 & 33.5 & 2.0 & 15.0 \\
TimeChat-Online$^\bigstar$ & 42.0 & 19.5 & 2.5 & 36.0 \\
\midrule
\method-4B & 61.5 & 26.0 & 1.0 & 11.5 \\
\method-2B & 60.0 & 28.5 & 1.5 & 10.0 \\
\method-0.8B & 50.0 & 32.0 & 1.0 & 17.0 \\
\bottomrule
\end{tabular}
\caption{\textbf{First alerts on OmniMMI-PA} (200 clips, \% of clips). On time means the first alert falls inside the annotated window, which gives the OmniMMI-PA score of \cref{tab:sota}. For M4, \cref{tab:sota} gives its paper's 25.5 instead, which scores the earlier frame that M4 names rather than the time it alerts. Early and late mean the first alert falls before or after the window. $^\bigstar$By per-second polling (\cref{sec:supp_polling}).}
\label{tab:supp_alerts}
\end{table}

\section{ProactiveVideoQA in Detail}
\label{sec:supp_lead}

PAUC averages over the relevant segments of a question, so a model that answers again in each segment covers more of them.
OneStreamer's lead over \method-4B comes from the EGO and TV domains, where it answers 2.0 and 3.4 times as often and covers 96.1\% and 70.6\% of the segments, against 75.2\% and 45.0\% for \method-4B.
In 250 of the 346 EGO segments that only OneStreamer answers, it repeats a sentence it has already said.
Where both models answer in a segment, the answers of \method-4B are rated higher in all four domains.
Counting one reply per segment, OneStreamer scores 44.8 and \method-4B 44.5, and counting only the first reply of each question, \method-4B leads, 32.5 to 31.5.

\section{More Qualitative Results}
\label{sec:supp_qual}
\Cref{fig:qual_twinpast,fig:qual_streambench} compare \method-0.8B with OneStreamer-4B on questions about the past. On TwinPast, the two videos of a pair end the same way, so a model that answers from the recent frames and a caption memory tends to give both the same answer. OneStreamer-4B does so on every pair shown, while \method-0.8B tells the twins apart, since it keeps the earlier seconds as stored KV and can retrieve them at the question. On StreamBench, the evidence for each question left the recent frames at least 40 seconds before the question. We show cases on which OneStreamer-4B fails. Over the full benchmarks, \method-0.8B, a fifth of the size of OneStreamer-4B, is ahead on StreamBench and 1.8\% behind on TwinPast (\cref{tab:sota}).

\section{Limitations}
\label{sec:supp_limits}
\method retrieves stored chunks for every question, also when the recent frames already hold the answer. A model that decides by itself when to look back could skip this step. Keeping the keys and values of every chunk needs disk space that grows with the length of the stream. \method is also not full duplex, so it does not take a new question while it answers one.

\section*{References}
{\small
\begin{list}{}{\setlength{\leftmargin}{2.1em}\setlength{\labelwidth}{1.8em}\setlength{\labelsep}{0.3em}\setlength{\itemsep}{0pt}\setlength{\parsep}{0pt}}
\item[{[69]}]\hypertarget{suppref.69}{}Hang Wu, Sherin Mary Mathews, Yujun Cai, Ming-Hsuan Yang, and Yiwei Wang. Semantic-aware adaptive visual memory for streaming video understanding. \emph{arXiv preprint arXiv:2605.07897}, 2026.
\end{list}}

\end{document}